\documentclass[letterpaper]{article} 
\usepackage{aaai2027}  
\usepackage[hyphens]{url}  
\usepackage{graphicx} 
\usepackage{natbib}  
\usepackage{caption} 
\usepackage{algorithm}
\usepackage{algorithmic}
\usepackage{amssymb}
\usepackage{amsmath}
\usepackage{multirow}
\usepackage{makecell}
\usepackage{subfigure}
\providecommand{\tscell}[3]{\ensuremath{#1\,/\,#2\,/\,#3}}

\usepackage{newfloat}
\usepackage{listings}

\DeclareCaptionStyle{ruled}{labelfont=normalfont,labelsep=colon,strut=off} 
\floatstyle{ruled}
\newfloat{listing}{tb}{lst}{}
\floatname{listing}{Listing}
\newcommand\ourmethod{CoMambaAD}
\usepackage{booktabs}

\title{\ourmethod{}: Expanded Convolutional State Space Duality for Multiscale Time Series Anomaly Detection}
\author{
Rui Wang\textsuperscript{\rm 1}\equalcontrib, Zexin Wu\textsuperscript{\rm 1}\equalcontrib, Xudong Mou\textsuperscript{\rm 1}, Tiejun Wang\textsuperscript{\rm 1}, Yilong Yang\textsuperscript{\rm 1}, Shiru Chen\textsuperscript{\rm 2}, Tianyu Wo\textsuperscript{\rm 1}, Hao Peng\textsuperscript{\rm 1}, Xudong Liu\textsuperscript{\rm 1}, Renyu Yang\textsuperscript{\rm 1}\corresponding
}
\affiliations{
    \textsuperscript{\rm 1}Beihang University\\

    \textsuperscript{\rm 2}Inspur Inc.\\
    ruiking@buaa.edu.cn, zexinwu@buaa.edu.cn, renyuyang@buaa.edu.cn
}

\begin{document}

\maketitle

\begin{abstract}
Unsupervised time series anomaly detection (TSAD) requires jointly modeling long-range temporal dependencies and fine-grained temporal--feature interactions. Existing state-space and convolutional hybrids typically extract global and local patterns independently or in parallel, leaving local features insufficiently informed by global context. We propose \ourmethod{}, a reconstruction-based encoder--decoder that performs progressive global-to-local refinement. Its Multiscale Temporal-Feature Fusion module first contextualizes the sequence using State Space Duality (SSD) and then applies Expanded Convolution (Ex-Conv) to refine multiscale temporal-feature neighborhoods through lightweight multi-branch convolutions. 
An Anomaly-Enhanced Compression-Reconstruction module further enforces reconstruction through a compact latent bottleneck without an encoder--decoder skip bypass, encouraging the model to retain recurring normal structure so that poorly represented deviations tend to produce larger residuals. 
We characterize the sequential dependency, derive the parameter and multiply--accumulate costs of Ex-Conv, and analyze the local rank constraint induced by the bottleneck. Against 27 baselines on six univariate and multivariate datasets, \ourmethod{} obtains macro-averages of 72.0\%, 91.0\%, and 72.0\% in Best RPA-F1, VUS-ROC, and VUS-PR, respectively, ranking first in Best RPA-F1 and VUS-PR and second in VUS-ROC among methods with complete results. 
\end{abstract}

\section{Introduction}
Time Series Anomaly Detection (TSAD) aims to identify temporal segments that deviate from regular behavior and is fundamental to applications such as the Internet of Things, network security, and industrial monitoring~\cite{conti2021survey,wang2025acbot}. In these domains, anomalies are sparse, heterogeneous, and expensive to label, making unsupervised detection a practical necessity. Real-world time series also exhibit dependencies across multiple temporal scales and, in multivariate settings, complex interactions among features. Importantly, these two structures are not independent: a short-term fluctuation may be normal under one long-term operating regime but anomalous under another. Effective TSAD therefore requires efficient global context modeling together with context-aware local and cross-feature extraction.

Existing methods differ in both their learning objectives and backbone architectures. Reconstruction and generation methods identify anomalies from reconstruction or prediction errors~\cite{mou2023deep,xia2022gan}; classification-based approaches learn from synthetically generated anomalies~\cite{wang2024cutaddpaste,jeong2023anomalybert,li2021cutpaste}; and contrastive methods separate normal and abnormal representations~\cite{wang2023deep,mou2026roca}. Regardless of the objective, the backbone determines which dependencies can be represented. LSTMs~\cite{malhotra2016lstm} require sequential computation, TCNs~\cite{carmona2021neural} have architecture-bounded receptive fields, and Transformers~\cite{xu2022anomaly} provide global interactions at quadratic time and memory cost. Consequently, simultaneously capturing long-range dependencies, fine-grained local patterns, and cross-feature relations remains challenging for long and high-dimensional series.

\begin{figure}[t]
  \centering
  \includegraphics[width=\linewidth]{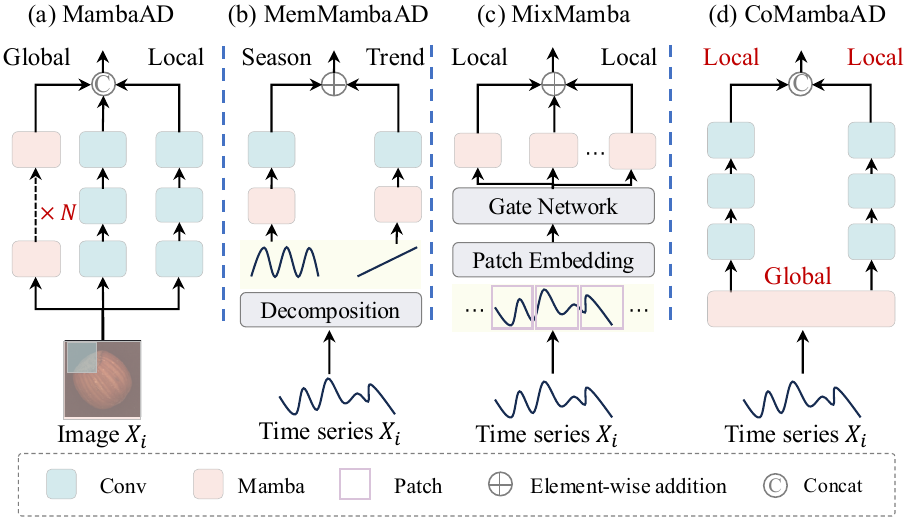}
  \caption{Comparison of representative global-local integration designs.}
  \label{motivation}
\end{figure}

Recent State Space Models (SSMs), including S4~\cite{gu2022efficiently}, Mamba~\cite{gu2023mamba}, and Mamba-2~\cite{dao2024transformers}, offer efficient long-sequence modeling and provide a promising alternative to attention. In particular, the State Space Duality (SSD) formulation of Mamba-2 combines input-dependent state updates with hardware-efficient global computation. Recent Mamba-based models, however, do not fully address the above TSAD requirement. MixMamba~\cite{alkilane2024mixmamba} employs Mamba experts mainly for classification and forecasting; MambaAD~\cite{he2024mambaad} combines Mamba and CNN branches for image anomaly detection; MemMambaAD~\cite{li2025memmambaad} couples sequence decomposition with a Mamba-TCN encoder; and MOC fuses parallel Mamba and CNN encoders under a one-class objective~\cite{wang2026moc}.
These approaches either target different tasks or process global and local information in separate or weakly coupled paths. With late fusion, the local operator extracts patterns without access to the global state, limiting its ability to distinguish context-dependent anomalies.

We propose \ourmethod{}, an encoder-decoder framework that progressively couples global temporal modeling and local temporal-feature extraction. Its Multiscale Temporal-Feature Fusion module first applies SSD to contextualize the entire sequence and then passes the resulting states to Expanded Convolution (Ex-Conv). Thus, instead of independently merging global and local features, Ex-Conv learns local corrections conditioned on global context. Ex-Conv interprets the latent representation as a time-feature map and uses circular feature expansion and lightweight multi-branch 2D convolutions to capture complementary temporal spans and feature neighborhoods. An Anomaly-Enhanced Compression-Reconstruction (AECR) module further restricts latent capacity, encouraging the decoder to model recurring structure so that poorly explained deviations tend to produce larger reconstruction errors.
We evaluate \ourmethod{} on six univariate and multivariate datasets using three metrics: Best RPA-F1, VUS-ROC, and VUS-PR. The latter two are threshold-independent. 
\ourmethod{} ranks first in macro-averaged Best RPA-F1 and VUS-PR and second in VUS-ROC, while ranking among the top two in Best RPA-F1 on every dataset. These results demonstrate strong peak detection performance and anomaly-score quality across operating thresholds.

In particular, this work makes the following contributions:  
\begin{itemize}
    \item We introduce a sequential SSD$\rightarrow$Ex-Conv framework in which local temporal-feature extraction is explicitly conditioned on globally contextualized states, addressing a limitation of independent or late-fusion designs.
    \item We develop Ex-Conv, which combines circular feature expansion with multiscale 2D convolutional branches, and derive its complete parameter cost including branch and fusion layers.
    \item We propose AECR as a structural bottleneck for reconstruction-based anomaly separation and provide a probabilistic interpretation of its MSE objective.
\end{itemize}

\section{Related Work}
\noindent\textbf{Deep TSAD.}
Deep TSAD methods mainly follow three learning paradigms. Reconstruction and prediction methods identify anomalies from reconstruction or prediction errors~\cite{malhotra2016lstm,xu2022anomaly,xie2025multivariate,xia2022gan}; classification-based approaches discriminate synthetically augmented anomalies~\cite{wang2024cutaddpaste,jeong2023anomalybert,li2021cutpaste}; and contrastive methods separate normal and abnormal representations~\cite{wang2023deep,mou2026roca,carmona2021neural}. These objectives commonly use LSTM, TCN, or Transformer backbones. LSTMs and TCNs emphasize sequential or local patterns, whereas Transformers capture global interactions at quadratic attention cost. Although patching and spectral designs improve efficiency~\cite{nie2023patchtst,eldele2024tslanet}, efficiently integrating long-range temporal context with cross-feature structure remains challenging.

\noindent\textbf{SSMs and Mamba-based Models.}
S4, Mamba, and Mamba-2 enable efficient long-sequence modeling~\cite{gu2022efficiently,gu2023mamba,dao2024transformers}. Recent TSAD variants couple dependencies in different ways: Chimera uses 2-D SSMs over time and variates~\cite{behrouz2024chimera}; MAAT combines sparse association attention with Mamba reconstruction~\cite{sellam2025mamba}; Qin et al.'s MambaAD learns bidirectional temporal and inter-signal views~\cite{qin2025mambaad}; MemMambaAD augments a decomposition-based Mamba--TCN encoder with prototype memory~\cite{li2025memmambaad}; and MOC fuses parallel Mamba and CNN encoders under a one-class objective~\cite{wang2026moc}. In contrast, \ourmethod{} studies a specific global-to-local dependency: Ex-Conv refines SSD-contextualized temporal--feature neighborhoods, while AECR forces reconstruction through a compact bottleneck.

\begin{figure*}[t]
  \centering
  \includegraphics[width=\linewidth]{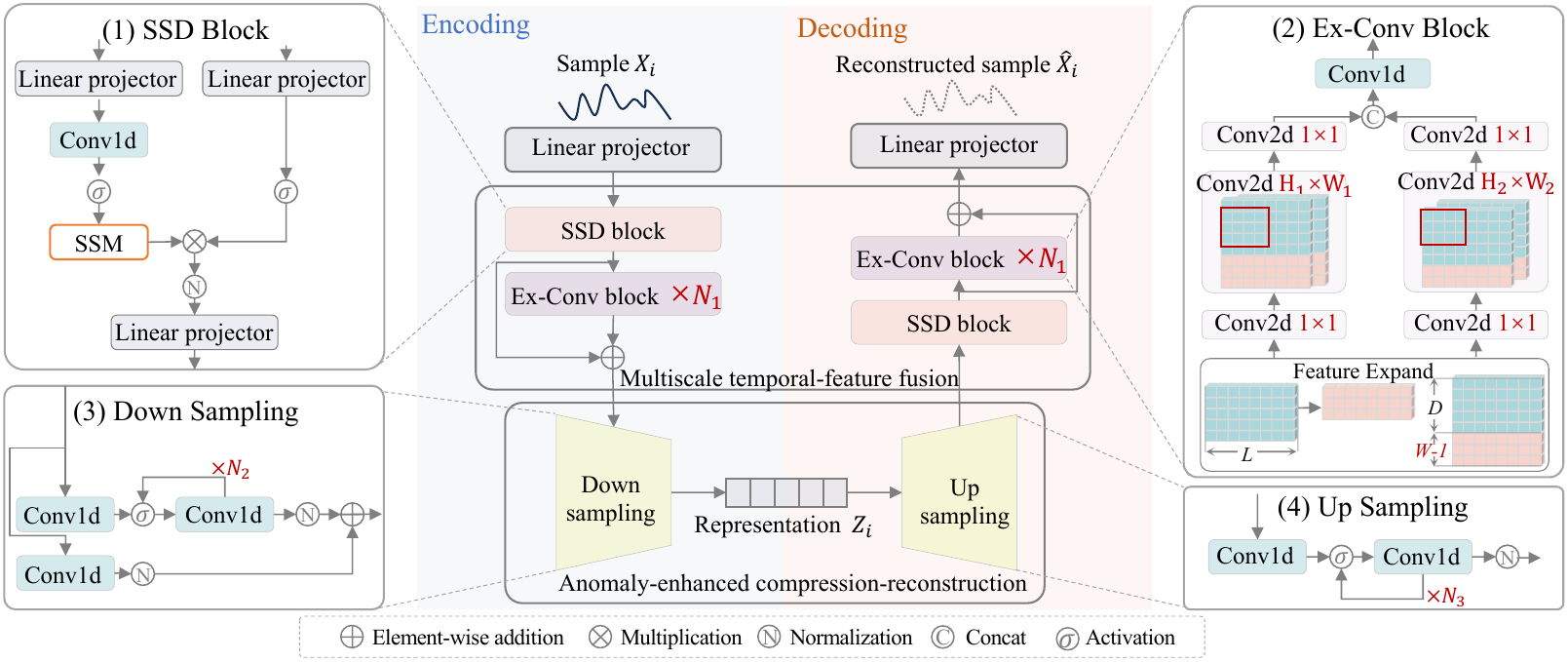}
  \caption{Architecture of \ourmethod{} framework.}
  \label{architecture}
\end{figure*}
 
\section{Methodology}

\subsection{Problem Definition}
Given a set of time series $Ts=\left\{{\bf X}_1,{\bf X}_2,\dots,{\bf X}_N\right\}$ containing $N$ samples.
A sample ${\bf X}_i=\left\{x_1,x_2,\dots,x_L\right\}$ is the collection of points in an $L$-length time period.
$x_{j}\in \mathop{\mathbb{R}}^{D}$ is a $D$-dimensional vector collected at timestamp $j$. 
The time series ${\bf X}_i$ is denoted as univariate if $D=1$, and as multivariate if $D>1$. 
Correspondingly, $Ts$ has a set of ground-truth labels $\mathcal{Y}=\left\{y_1, y_2,\dots, y_N\right\}$ with $y_i\in \{0,1\}$, indicating that the sample ${\bf X}_i$ is normal (0) or anomalous (1).
TSAD task is to predict if an observation ${\bf X}_i$ is anomalous ($\hat{y}_{i}=1$) or not ($\hat{y}_{i}=0$) on the testing set. 
AD models typically train detection models on the training set, and the trained model calculates an anomaly score $S_{i}$, and a predicted label $\hat{y}_{i}$ can be obtained by comparing $S_{i}$ to a predefined threshold $\tau$.

\subsection{Architecture}
\label{sec:arch} 
The core motivation of \ourmethod{} is that local deviations can be interpreted reliably only in their global context: the same short-term pattern may be normal under one temporal regime but anomalous under another, and its meaning may further depend on relations among variables. Global and local representations should therefore not be learned in independent branches. Instead, we first contextualize the complete sequence and then use the resulting states to guide local temporal-feature extraction, yielding a progressive global-to-local representation.

Figure~\ref{architecture} shows the resulting encoder-decoder with three functional modules: a \textit{Linear Projector (LP)}, \textit{Multiscale Temporal-Feature Fusion (MSTF)}, and \textit{Anomaly-Enhanced Compression-Reconstruction (AECR)}. LP maps inputs of different dimensionalities into a shared latent space. MSTF realizes the core global-to-local ordering: SSD captures global temporal context, after which Ex-Conv refines multiscale temporal and cross-feature patterns conditioned on that context. 
AECR compresses and reconstructs the representation, restricting latent capacity so that the model emphasizes recurring structure; deviations that are poorly explained by this structure tend to produce larger reconstruction errors. 
We further justify these design choices through an analysis of the sequential dependency, the complete parameter cost of Ex-Conv, and the bottleneck interpretation of AECR.

In the encoding phase, given a normalized input time series $X_i\in\mathop{\mathbb{R}}^{L\times D}$, the LP module first maps 
each time step into a fixed-size latent vector space 
with $D_p$ dimensions. 
The resultant projection $P_i\in\mathop{\mathbb{R}}^{L\times D_p}$ 
enhances the model's capacity to fuse fine-grained temporal 
and cross-feature details by unifying the input $X_i$ into a consistent high-dimensional space. 
Afterwards, $P_i$ is sequentially passed through MSTF and the downsampling block to obtain the bottleneck representation $Z_i\in\mathbb{R}^{L_r\times C_r}$, where $L_r$ and $C_r$ denote its temporal length and feature dimension, respectively.
In the decoder phase, $Z_i$ is fed into the upsampling block, MSTF, and LP to reconstruct the time-series output $\hat{X}_i$.
The loss function is determined by the reconstruction error between the input $X_i$ and the reconstructed output $\hat{X}_i$.  
The reconstruction error also serves as the anomaly score in the inference phase. 
A sample is recognized as anomalous if the score exceeds a pre-defined threshold.

\subsection{Multiscale Temporal-Feature Fusion}
\label{sec:MSTF}
MSTF incorporates temporal dependencies and feature dimensions, by cascading the \textit{SSD block} from Mamba-2 for modeling global temporal dependencies and stacking $N_1$ \textit{Ex-Conv blocks} for retaining local temporal patterns and cross-feature correlations as follows:
\begin{equation}
E_i = \text{Ex-Conv}(M_i), M_i = \text{SSD}(P_i).
\label{Ex_conv}
\end{equation}

$\text{Ex-Conv}(M_i)$ is complementary to $\text{SSD}(P_i)$, by focusing on short-range dynamics and channel-wise dependencies, making such a combination more expressive and robust for anomaly detection.

\subsubsection{SSD Block}
As shown in Fig.~\ref{architecture}(1), the SSD layer leverages the duality between SSMs and structured linear attention for efficient long-range temporal modeling.

\textit{Head-wise Input-Dependent SSD.}
Following Mamba-2~\cite{dao2024transformers}, our SSD configuration expands $P_i$ from the model width $D_p$ to an internal SSM width $d_{\mathrm{ssm}}=eD_p$ and partitions it into $N_h$ heads, $\mathbf{U}_i^{(h)}\in\mathbb{R}^{L\times d_h}$, where $d_{\mathrm{ssm}}=N_hd_h$. We use an expansion factor $e=2$. Input projections generate a positive step size $\Delta_{i,t}^{(h)}$ per head and state vectors shared within groups; let $\mathbf{B}_{i,t}^{(h)},\mathbf{C}_{i,t}^{(h)}\in\mathbb{R}^{S_d}$ denote those assigned to head $h$. Each head has a learned scalar $A_h<0$ and discrete decay
\begin{equation}
\alpha_{i,t}^{(h)}=\exp\!\left(\Delta_{i,t}^{(h)}A_h\right),
\quad
\overline{\mathbf{B}}_{i,t}^{(h)}
=\Delta_{i,t}^{(h)}\mathbf{B}_{i,t}^{(h)}.
\label{ssd_discretization}
\end{equation}
Thus, the state transition is $\alpha_{i,t}^{(h)}I_{S_d}$ rather than an unconstrained diagonal matrix. The recurrent form is
\begin{equation}
\begin{aligned}
\mathbf{S}_{i,t}^{(h)}
&=\alpha_{i,t}^{(h)}\mathbf{S}_{i,t-1}^{(h)}
+\overline{\mathbf{B}}_{i,t}^{(h)}
\bigl(\mathbf{U}_{i,t}^{(h)}\bigr)^\top,\\
\mathbf{Y}_{i,t}^{(h)}
&=\bigl(\mathbf{C}_{i,t}^{(h)}\bigr)^\top
\mathbf{S}_{i,t}^{(h)},
\end{aligned}
\label{ssd_recurrence}
\end{equation}
where $\mathbf{S}_{i,t}^{(h)}\in\mathbb{R}^{S_d\times d_h}$.

\textit{Structured Matrix Form.}
Unrolling Eq.~\ref{ssd_recurrence} gives $\mathbf{Y}_i^{(h)}=\mathcal{M}_i^{(h)}\mathbf{U}_i^{(h)}$, where
\begin{equation}
[\mathcal{M}_i^{(h)}]_{tj}=
\begin{cases}
\bigl(\mathbf{C}_{i,t}^{(h)}\bigr)^\top
\overline{\mathbf{B}}_{i,j}^{(h)}
\displaystyle\prod_{k=j+1}^{t}\alpha_{i,k}^{(h)}, & j\leq t,\\
0, & j>t.
\end{cases}
\label{ssd_matrix}
\end{equation}
The decay products form a causal 1-semiseparable mask. SSD exploits this structure to model dense prefix dependencies with linear scaling in $L$, without materializing an $L\times L$ mixing matrix. Each head adds a learned skip, $\mathbf{Y}_i^{(h)}\leftarrow\mathbf{Y}_i^{(h)}+D_h\mathbf{U}_i^{(h)}$, before the heads are concatenated into $M'_i\in\mathbb{R}^{L\times d_{\mathrm{ssm}}}$.

\textit{Gated Fusion.} With the default post-gate normalization in Mamba-2, the block output is
\begin{equation}
\begin{aligned}
G_i&=\text{Linear}_{g}(P_i)
\in\mathbb{R}^{L\times d_{\mathrm{ssm}}},\\
M_i&=\text{Linear}_{o}\!\left(\text{RMSNorm}\!\left(
M'_i\odot\text{SiLU}(G_i)\right)\right)
\in\mathbb{R}^{L\times D_p}.
\end{aligned}
\label{eq:5}
\end{equation}
Here, $G_i$ is the gate projection, $\odot$ denotes element-wise multiplication, and $\text{Linear}_{o}$ maps $d_{\mathrm{ssm}}$ back to $D_p$.

\subsubsection{Circular Feature Expansion}
As shown in Fig.~\ref{architecture}(2), Ex-Conv treats the SSD output $M_i\in\mathbb{R}^{L\times D_p}$ as a two-dimensional map over time and learned feature coordinates. These coordinates do not inherit a fixed ordering from the raw sensors; instead, LP, SSD, and Ex-Conv are jointly optimized, allowing the latent representation to adapt to the local operator.

For branch $k$, we circularly extend the feature axis by $W_k-1$ positions ($1\leq W_k\leq D_p$):
\begin{equation}
\widetilde{M}_i^{(k)}
=\operatorname{CircPad}_{f}(M_i,W_k-1).
\label{feature_expansion}
\end{equation}
Here, $\operatorname{CircPad}_{f}$ appends the first $W_k-1$ latent coordinates to the end of each time step, giving $\widetilde{M}_i^{(k)}\in\mathbb{R}^{L\times(D_p+W_k-1)}$. 
A valid convolution of width $W_k$ therefore returns exactly $D_p$ feature positions. This operation is applied to learned features rather than raw sensor channels. 
It avoids zero padding at the feature boundaries and does not imply that the sensors are physically arranged in a circle.

After adding a singleton channel dimension, branch $k$ applies a $1\times1$ projection, a temporal-feature convolution with kernel $(H_k,W_k)$, and a final $1\times1$ projection:
\begin{equation}
E_i^{(k)}
=\phi_{1\times1}^{(k,3)}
\!\left(\phi_{H_k\times W_k}^{(k,2)}
\!\left(\phi_{1\times1}^{(k,1)}
\!\left(\widetilde{M}_i^{(k)}\right)\right)\right)
\in\mathbb{R}^{L\times D_p},
\label{local_feature_1}
\end{equation}
where the three convolutions map $1\!\rightarrow\!C_k$, $C_k\!\rightarrow\!C_k$, and $C_k\!\rightarrow\!1$ channels, respectively. The temporal axis is padded to preserve length, whereas the expanded feature axis uses valid convolution. ReLU follows the first projection; LeakyReLU and dropout follow the middle convolution; and the final projection is linear. Different $(H_k,W_k)$ capture complementary temporal spans and latent-feature neighborhoods.

The branch outputs are concatenated along the feature dimension, fused by a Conv1d layer, and added to the SSD output:
\begin{equation}
E_i=\operatorname{Conv1d}\!\left(
\operatorname{Concat}_{f,k=1}^{K}E_i^{(k)}\right)+M_i
\in\mathbb{R}^{L\times D_p}.
\label{local_feature_2}
\end{equation}
The residual path preserves the globally contextualized representation, while the fusion layer learns an additive local refinement. We use $K=2$ in all experiments.

\subsection{Anomaly-Enhanced Compression Reconstruction}
\label{sec:AECR}
Inspired by the Information Bottleneck (IB) principle, anomaly-enhanced compression reconstruction (AECR) imposes an architectural bottleneck on the reconstruction path. It encourages the model to retain recurring structure while discarding idiosyncratic variation; rare deviations that are poorly represented by the bottleneck tend to yield larger reconstruction errors.
As shown in Fig.~\ref{architecture}(3) and (4), the AECR module consists of a \textit{Down Sampling Block} and an \textit{Up Sampling Block}.

\textit{Down Sampling Block.} 
This block adopts a multi-path convolutional structure combined with residual connections to preserve critical temporal semantics. 
The MSTF output $E_i$ is then processed by $N_2$ stacked Conv1d layers to reduce the sequence length from $L$ to $L_r=L/s$, where $s$ is the temporal downsampling factor. A residual path projects $E_i$ to the same bottleneck shape. The two paths produce
\begin{equation}
Z_i=\text{LN}(\text{Conv1d}^{(N_2)}(E_i))+\text{Res}(E_i)
\in\mathbb{R}^{L_r\times C_r},
\end{equation}
where $C_r$ is the bottleneck feature dimension.

\textit{Up Sampling Block.} 
This block directly takes $Z_i$ and expands its feature dimension as $\widetilde{Z}_i=\operatorname{GeLU}(\text{Conv1d}(Z_i))$. Then, $N_3$ stacked 1D transposed convolutions (T-Conv1d), with GeLU between adjacent layers, restore the original length $L$:
\begin{equation}
\hat{E}_i = \text{LN}(\text{T-Conv1d}^{(N_3)}(\widetilde{Z}_i)).
\end{equation}
We omit residual connections during this phase to skip low-resolution noise that may impair reconstruction quality.

\subsection{Training Objective}
The total loss of the \ourmethod{} framework is defined as the Mean Squared Error (MSE) between the original time series $X$ and the reconstructed time series $\hat{X}$:
\begin{equation}
\min_{\Theta}\mathcal{L}_{\mathrm{total}}
=
\frac{1}{BLD}
\sum_{i=1}^{B}\sum_{j=1}^{L}
\left\|x_{ij}-\hat{x}_{ij}\right\|_2^2,
\end{equation}
where $B$ is the batch size and $L$ is the sequence length.

In the inference phase, we use the sample-wise reconstruction error as the anomaly score. 
For a given time series sample $X_i$, the anomaly score $S_i$ can be defined as:
\begin{equation}
S_i
=
\frac{1}{LD}
\sum_{j=1}^{L}
\left\|x_{ij}-\hat{x}_{ij}\right\|_2^2.
\end{equation}
To determine whether the sample ${\bf X}_i$ is anomalous, we only need to compare $S_i$ against a pre-defined threshold $\tau$:
\begin{equation}  
y_{i} = 
\begin{cases}
\text{1, anomalous}, & \text{if } S_{i} > \tau \\
\text{0, normal}, & \text{otherwise.}
\end{cases}
\label{ADdetection}
\end{equation}
The comprehensive algorithm is outlined in Supplementary Material, Sec.~A.

\subsection{Theoretical Analysis and Discussion}
\label{sec:design_analysis}
SSD, convolution, and architectural bottlenecks are established components; our contribution lies in their dependency structure and the temporal-feature parameterization of Ex-Conv. We next formalize these properties and state the scope of the resulting claims rather than asserting a universal detection guarantee.

\textit{Sequential versus parallel integration.}
Let $F_g$ and $F_l$ denote global and local operators, respectively. A late-fusion parallel design and the sequential design used by \ourmethod{} can be written as
\begin{equation}
\begin{aligned}
H_{\mathrm{par}} &= \mathcal{G}\!\left([F_g(X)\,\|\,F_l(X)]\right),\\
H_{\mathrm{seq}} &= F_l(F_g(X))+F_g(X),
\end{aligned}
\label{integration_comparison}
\end{equation}
where $\mathcal{G}$ is a fusion operator and $\|$ denotes concatenation. In $H_{\mathrm{par}}$, the local representation is computed directly from $X$ and has no computational path from $F_g(X)$ before fusion. In $H_{\mathrm{seq}}$, the input to $F_l$ is itself globally contextualized. By the chain rule,
\begin{equation}
J_{\mathrm{seq}}(X)
=\left[I+J_{F_l}(F_g(X))\right]J_{F_g}(X).
\label{sequential_jacobian}
\end{equation}
Thus, Ex-Conv learns a local correction conditioned on the SSD representation, while the identity term provides a direct path for the global representation. This establishes a functional distinction between the two integration modes, not a universal performance guarantee; Table~\ref{tab_ablation_final} evaluates the effect of the ordering empirically.

\textit{Parameter and computation cost of Ex-Conv.}
Consider $K$ branches, where branch $k$ uses $C_k$ internal channels and kernel $(H_k,W_k)$. Ignoring biases, its $1\!\rightarrow\!C_k$ projection, $C_k\!\rightarrow\!C_k$ temporal-feature convolution, and $C_k\!\rightarrow\!1$ projection require $2C_k+H_kW_kC_k^2$ parameters. A Conv1d fusion with temporal kernel size $Q$ maps $KD_p$ channels to $D_p$ channels. Hence,
\begin{equation}
P_{\mathrm{Ex}}
=\sum_{k=1}^{K}\!\left(2C_k+H_kW_kC_k^2\right)
+QKD_p^2.
\label{exconv_parameters}
\end{equation}
A full-channel 1D convolution with temporal kernel size $H$ requires $P_{\mathrm{1D}}=HD_p^2$ parameters. Let $P_{\mathrm{br}}$ denote the summation term in Eq.~\ref{exconv_parameters}. Then $P_{\mathrm{Ex}}<P_{\mathrm{1D}}$ exactly when $P_{\mathrm{br}}<(H-QK)D_p^2$, which requires $H>QK$ and sufficiently narrow branches. Because the fusion term remains quadratic in $D_p$, Ex-Conv offers a configuration-dependent parameter reduction rather than an improved asymptotic order. With length-preserving temporal padding and valid convolution on the expanded feature axis, the per-sample number of multiply--accumulate operations (MACs) is
\begin{equation}
\begin{aligned}
\mathrm{MAC}_{\mathrm{Ex}}
&=L\sum_{k=1}^{K}(2D_p+W_k-1)C_k\\
&\quad+LD_p\sum_{k=1}^{K}H_kW_kC_k^2+LQKD_p^2.
\end{aligned}
\label{exconv_macs}
\end{equation}
Biases, activations, data movement, and residual addition are excluded. For fixed branch widths and kernels, branch MACs scale linearly with $LD_p$, while the fusion cost remains quadratic in $D_p$.

\textit{Low-rank bottleneck interpretation of AECR.}
Because no encoder--decoder skip connection bypasses $Z_i$, the reconstruction factors through the compressed representation. Let $Z_i=e_\psi(X_i)\in\mathbb{R}^{L_r\times C_r}$ and $\hat{X}_i=d_\theta(Z_i)\in\mathbb{R}^{L\times D}$, where $L_rC_r<LD$.
For a differentiable mapping $f$, let $J_f(U)$ denote its matrix-form Jacobian with respect to all entries of $U$. Thus, $J_{e_\psi}(X_i)\in\mathbb{R}^{L_rC_r\times LD}$ and $J_{d_\theta}(Z_i)\in\mathbb{R}^{LD\times L_rC_r}$, and the chain rule gives
\begin{equation}
\begin{aligned}
J_{d_\theta\circ e_\psi}(X_i)
=J_{d_\theta}(Z_i)J_{e_\psi}(X_i),\\
\operatorname{rank}\!\left(J_{d_\theta\circ e_\psi}(X_i)\right)
\leq L_rC_r<LD.
\end{aligned}
\label{aecr_rank}
\end{equation}
Thus, the end-to-end reconstruction map can locally transmit at most $L_rC_r$ independent variation directions, providing a precise structural interpretation of the compression bottleneck. Assuming independent Gaussian observation noise with variance $\sigma^2$ for each entry of $X_i$,
\begin{equation}
-\log p_\theta(X_i\mid Z_i)
=\frac{1}{2\sigma^2}\lVert X_i-\hat{X}_i\rVert_F^2+\mathrm{const.},
\label{gaussian_reconstruction}
\end{equation}
so minimizing MSE is equivalent to maximum likelihood under this observation model. Unlike a variational Information Bottleneck objective~\cite{alemi2017deep}, AECR introduces neither an explicit mutual-information regularizer nor a variational bound on $I(X;Z)$. We therefore interpret it as an architectural low-rank bottleneck, not as exact IB optimization. 
When recurring regular patterns dominate training, the restricted reconstruction map is encouraged to represent their common variations, while poorly explained deviations tend to produce larger residuals; this is an inductive bias rather than a guarantee for every anomaly.

\begin{table*}[t]
\centering
{\small
\setlength{\tabcolsep}{1mm}
\begin{tabular}{@{}lcccccc@{}}
\toprule
    Method & AIOps & UCR & Exathlon & SMD & ESA & SWaT \\
    \midrule
    IF & \tscell{3.9}{87.3}{23.3} & \tscell{4.5}{54.1}{3.4} & \tscell{16.9}{84.0}{33.9} & \tscell{6.0}{88.1}{42.0} & \tscell{0.1}{99.4}{64.7} & \tscell{13.3}{70.3}{51.1} \\
    DAMP & \tscell{0.1}{51.0}{4.9} & \tscell{32.3}{71.9}{22.6} & \tscell{1.8}{52.0}{6.6} & \tscell{4.3}{50.7}{8.1} & \tscell{0.1}{50.3}{0.9} & \tscell{0.7}{27.2}{10.8} \\
    RAS & \tscell{5.4}{83.3}{23.0} & \tscell{0.6}{70.1}{6.8} & \tscell{14.4}{83.2}{32.5} & \tscell{8.7}{73.9}{18.1} & \tscell{1.7}{87.7}{7.8} & \tscell{9.6}{54.3}{13.8} \\
        \midrule
    LSTM-ED & \tscell{14.2}{78.4}{21.1} & \tscell{18.2}{50.9}{2.9} & \tscell{24.6}{69.3}{20.1} & \tscell{30.9}{85.6}{48.0} & \tscell{\mbox{47.6}}{\mbox{94.9}}{\mbox{65.7}} & \tscell{3.3}{63.3}{45.1} \\
    Deep SVDD & \tscell{23.4}{77.2}{22.8} & \tscell{48.4}{71.5}{11.8} & \tscell{33.0}{87.8}{47.3} & \tscell{48.2}{94.7}{62.6} & \tscell{4.0}{96.3}{41.4} & \tscell{9.7}{62.4}{26.9} \\
    AOC & \tscell{38.9}{87.5}{37.1} & \tscell{20.8}{69.9}{10.9} & \tscell{35.5}{91.8}{55.7} & \tscell{60.7}{96.5}{75.0} & \tscell{55.1}{97.2}{66.4} & \tscell{27.6}{64.5}{44.5} \\
    TCC & \tscell{3.0}{70.5}{15.2} & \tscell{0.5}{70.6}{10.4} & \tscell{13.2}{85.3}{36.8} & \tscell{9.3}{77.3}{29.3} & \tscell{12.3}{81.2}{26.8} & \tscell{11.2}{65.7}{40.5} \\
    AnoTrans & \tscell{0.7}{85.3}{69.0} & \tscell{5.8}{83.9}{33.7} & \tscell{6.7}{96.6}{93.6} & \tscell{17.4}{92.7}{68.4} & \tscell{1.1}{49.3}{1.0} & \tscell{31.8}{77.0}{34.3} \\
    MTSCAD & \tscell{43.8}{76.4}{12.5} & \tscell{10.1}{61.3}{5.3} & \tscell{27.2}{73.4}{28.5} & \tscell{51.9}{74.3}{19.3} & \tscell{51.6}{91.5}{10.8} & \tscell{19.7}{49.9}{13.8} \\
    TranAD & \tscell{8.6}{83.5}{25.1} & \tscell{6.8}{63.1}{5.3} & \tscell{36.8}{86.3}{34.4} & \tscell{55.3}{90.9}{51.7} & \tscell{60.0}{\mathbf{99.9}}{\mathbf{92.9}} & \tscell{23.7}{68.5}{48.7} \\
    RedLamp & \tscell{23.7}{95.7}{74.2} & \tscell{1.4}{69.9}{12.1} & \tscell{69.8}{99.2}{98.0} & \tscell{55.0}{99.3}{95.2} & \tscell{39.2}{98.3}{70.3} & \tscell{27.6}{59.0}{40.4} \\
    CAP& \tscell{\mathbf{77.7}}{95.1}{69.0} & \tscell{\mathbf{68.8}}{77.1}{21.2} & \tscell{50.5}{94.2}{67.8} & \tscell{8.9}{84.0}{44.4} & \tscell{5.9}{90.0}{59.0} & \tscell{\mathbf{45.7}}{73.4}{58.9} \\
    SHUE & \tscell{12.5}{85.6}{33.2} & \tscell{9.8}{69.9}{7.7} & \tscell{12.2}{85.7}{37.9} & \tscell{20.8}{88.0}{47.4} & \tscell{15.5}{\underline{99.5}}{\underline{74.3}} & \tscell{29.3}{89.5}{68.6} \\
    D3R & \tscell{9.2}{81.3}{14.3} & \tscell{0.1}{51.8}{2.9} & \tscell{3.9}{65.9}{13.9} & \tscell{50.0}{80.1}{46.5} & \tscell{\mathbf{88.9}}{74.2}{25.7} & \tscell{3.8}{67.1}{23.6} \\
    CATCH & \tscell{2.0}{92.1}{46.1} & \tscell{0.2}{78.8}{15.5} & \tscell{10.4}{96.3}{83.3} & \tscell{5.3}{89.0}{45.1} & \tscell{0.4}{82.3}{5.2} & \tscell{5.3}{84.0}{45.6} \\
    MtsCID & \tscell{7.3}{90.3}{69.3} & \tscell{0.4}{76.8}{33.0} & \tscell{21.6}{94.3}{92.2} & \tscell{9.9}{77.7}{65.4} & \tscell{2.4}{54.8}{10.3} & \tscell{5.4}{56.8}{32.5} \\
    COUTA & \tscell{1.6}{64.9}{13.0} & \tscell{16.2}{54.7}{3.4} & \tscell{14.0}{89.2}{66.5} & \tscell{4.3}{78.3}{39.8} & \tscell{0.6}{82.8}{4.9} & \tscell{1.0}{39.8}{14.9} \\
    DCDetector & \tscell{7.3}{80.7}{70.8} & \tscell{0.4}{60.9}{30.4} & \tscell{22.1}{94.3}{92.5} & \tscell{9.8}{77.4}{66.3} & \tscell{0.1}{50.3}{2.2} & \tscell{1.7}{57.3}{34.2} \\
    OMNI & \tscell{8.5}{85.5}{68.5} & \tscell{0.8}{76.5}{32.6} & \tscell{12.2}{75.5}{46.6} & \tscell{3.5}{52.5}{23.3} & \tscell{0.2}{47.2}{1.6} & \tscell{3.8}{52.5}{31.3} \\
    GDN3 & \tscell{\mbox{--}}{\mbox{--}}{\mbox{--}} & \tscell{\mbox{--}}{\mbox{--}}{\mbox{--}} & \tscell{1.5}{58.0}{8.6} & \tscell{15.4}{74.0}{35.2} & \tscell{3.7}{25.2}{5.5} & \tscell{1.3}{43.3}{17.4} \\
    PatchTST & \tscell{55.0}{\mathbf{99.5}}{\mathbf{98.0}} & \tscell{1.6}{77.4}{16.9} & \tscell{49.6}{92.7}{58.1} & \tscell{58.4}{\mathbf{99.8}}{\mathbf{98.8}} & \tscell{64.3}{63.4}{38.7} & \tscell{30.7}{67.5}{29.9} \\
    TimesNet & \tscell{54.1}{\underline{99.5}}{\underline{97.9}} & \tscell{3.6}{\underline{91.0}}{37.4} & \tscell{52.5}{95.0}{67.8} & \tscell{55.5}{\underline{99.7}}{\underline{98.6}} & \tscell{64.3}{66.1}{43.3} & \tscell{42.3}{69.3}{33.1} \\
    TSLANet & \tscell{33.0}{99.2}{95.8} & \tscell{2.0}{77.9}{15.7} & \tscell{40.4}{92.8}{56.5} & \tscell{33.7}{99.4}{97.7} & \tscell{53.5}{63.7}{35.0} & \tscell{41.1}{88.3}{64.9} \\
    \midrule
    MixMamba & \tscell{16.8}{75.7}{12.4} & \tscell{12.8}{62.5}{4.9} & \tscell{31.8}{73.7}{32.1} & \tscell{27.8}{68.1}{17.6} & \tscell{25.6}{91.2}{10.7} & \tscell{2.5}{54.2}{14.2} \\
    MambaAD & \tscell{61.4}{93.7}{48.2} & \tscell{3.5}{60.4}{7.5} & \tscell{\underline{73.0}}{94.3}{76.2} & \tscell{\underline{75.0}}{93.7}{60.4} & \tscell{63.1}{98.2}{66.1} & \tscell{25.8}{55.1}{37.8} \\
    MemMambaAD & \tscell{19.6}{96.0}{81.3} & \tscell{11.5}{90.2}{\underline{42.8}} & \tscell{53.8}{\underline{99.5}}{\underline{99.6}} & \tscell{20.0}{95.5}{82.7} & \tscell{\mbox{37.9}}{\mbox{80.0}}{\mbox{25.7}} & \tscell{31.4}{\underline{92.0}}{\underline{74.6}} \\
    MOC & \tscell{55.6}{92.0}{48.6} & \tscell{6.7}{68.2}{8.6} & \tscell{38.1}{89.7}{56.6} & \tscell{38.6}{86.5}{48.4} & \tscell{3.0}{79.7}{15.2} & \tscell{27.0}{73.6}{49.9} \\
    \midrule
    \textbf{CoMambaAD} & \tscell{\underline{76.1}}{92.4}{50.6} & \tscell{\underline{60.1}}{\mathbf{99.2}}{\mathbf{98.4}} & \tscell{\mathbf{96.7}}{\mathbf{99.9}}{\mathbf{100.0}} & \tscell{\mathbf{75.0}}{93.3}{59.1} & \tscell{\underline{81.6}}{67.8}{35.5} & \tscell{\underline{42.6}}{\mathbf{93.3}}{\mathbf{88.1}} \\
    \multicolumn{7}{@{}l@{}}{\textbf{Macro avg. (rank; $\Delta$):
72.0 (1st; +21.7) / 91.0 (2nd; $-$1.2) / 72.0 (1st; +4.2)}} \\
    \bottomrule
\end{tabular}
}
\caption{Results (\%) on six datasets: Best RPA-F1 / VUS-ROC / VUS-PR. Values are five-seed means. GDN3 does not support univariate datasets. Best/second-best are bold/underlined. Macro-average ranks and $\Delta$ are computed over six datasets; $\Delta$ denotes the margin over the runner-up when ranked first, or the gap to the best method when ranked second.}
\label{tab:main_results_mean}
\end{table*}

\section{Evaluation}

\subsection{Experiment Setup}
\paragraph{Datasets.}
We evaluate on six TSAD datasets: AIOps~\cite{KPI} and UCR~\cite{wu2021current} are univariate, while Exathlon~\cite{jacob2020exathlon}, SMD~\cite{li2021multivariate}, ESA~\cite{kotowski2024european}, and SWaT~\cite{mathur2016swat} are multivariate. 
Each series is segmented using a fixed-length sliding window; complete statistics and split details are provided in Supplementary Material, Sec.~B.

\noindent\textbf{Metrics.} 
Based on recent studies~\cite{wang2024cutaddpaste}, we adopt the best Revised Point Adjusted (RPA) F1 score~\cite{hundman2018detecting}, volume under the surface (VUS)-ROC, and VUS-PR~\cite{paparrizos2022volume} as evaluation metrics for assessing model detection performance.
Best RPA-F1 evaluates the best attainable detection performance over the possible threshold range and is used solely as a post-hoc evaluation metric.
It represents the peak performance achievable by the TSAD model.
VUS-ROC and VUS-PR are threshold-independent.

\noindent\textbf{Baselines.} We compare \ourmethod{} with 27 baselines in three groups.
\textit{Traditional methods:} 
IF~\cite{liu2012isolation}, DAMP~\cite{lu2022matrix}, and Randomized Anomaly Score (RAS)~\cite{kim2022towards}.
\textit{Deep learning methods:} 
LSTM-ED~\cite{malhotra2016lstm}, Deep SVDD~\cite{ruff2018deep}, AOC~\cite{mou2023deep}, TCC~\cite{sohn2020learning}, AnoTrans~\cite{xu2022anomaly},  MTSCAD \cite{si2023beyond}, TranAD~\cite{tuli2022tranad},
RedLamp~\cite{obata2025robust}, CAP~\cite{wang2024cutaddpaste}, SHUE~\cite{feng2024sensitivehue}, D3R~\cite{wang2023drift}
CATCH~\cite{wu2025catch}, MtsCID~\cite{xie2025multivariate}, COUTA~\cite{xu2024calibrated}
DCDetector~\cite{yang2023dcdetector},
OMNI~\cite{su2019robust}, GDN3~\cite{deng2021graph},PatchTST~\cite{nie2023patchtst}, TimesNet~\cite{wu2023timesnet}, and TSLANet~\cite{eldele2024tslanet}. 
\textit{Mamba-based methods:} MixMamba~\cite{alkilane2024mixmamba}, MambaAD~\cite{he2024mambaad}, MemMambaAD~\cite{li2025memmambaad}, and MOC~\cite{wang2026moc}.

\noindent\textbf{Implementation Details.} 
For stochastic methods, the main table reports the mean over five runs initialized with different random seeds. Complete experimental settings and mean$\pm$standard-deviation results are provided in Supplementary Material, Secs.~B and~C, respectively.

\subsection{Overall Performance \label{sec_perf_exp}}
\noindent\textbf{Model Effectiveness.}
Table~\ref{tab:main_results_mean} compares all methods on three metrics. Across six datasets, \ourmethod{} obtains macro-averages of 72.0\%, 91.0\%, and 72.0\%, ranking first in Best RPA-F1 and VUS-PR and second in VUS-ROC among methods with complete results. It leads the runner-up by 21.7 points in Best RPA-F1 and 4.2 points in VUS-PR, while trailing the best VUS-ROC by only 1.2 points. Moreover, it ranks among the top two in Best RPA-F1 on every dataset, spanning both univariate and multivariate datasets. Overall, these results support our central premise that globally contextualized local refinement enables robust anomaly detection across diverse time-series settings.

\begin{figure}[t]
    \centering
    \includegraphics[width=\columnwidth]{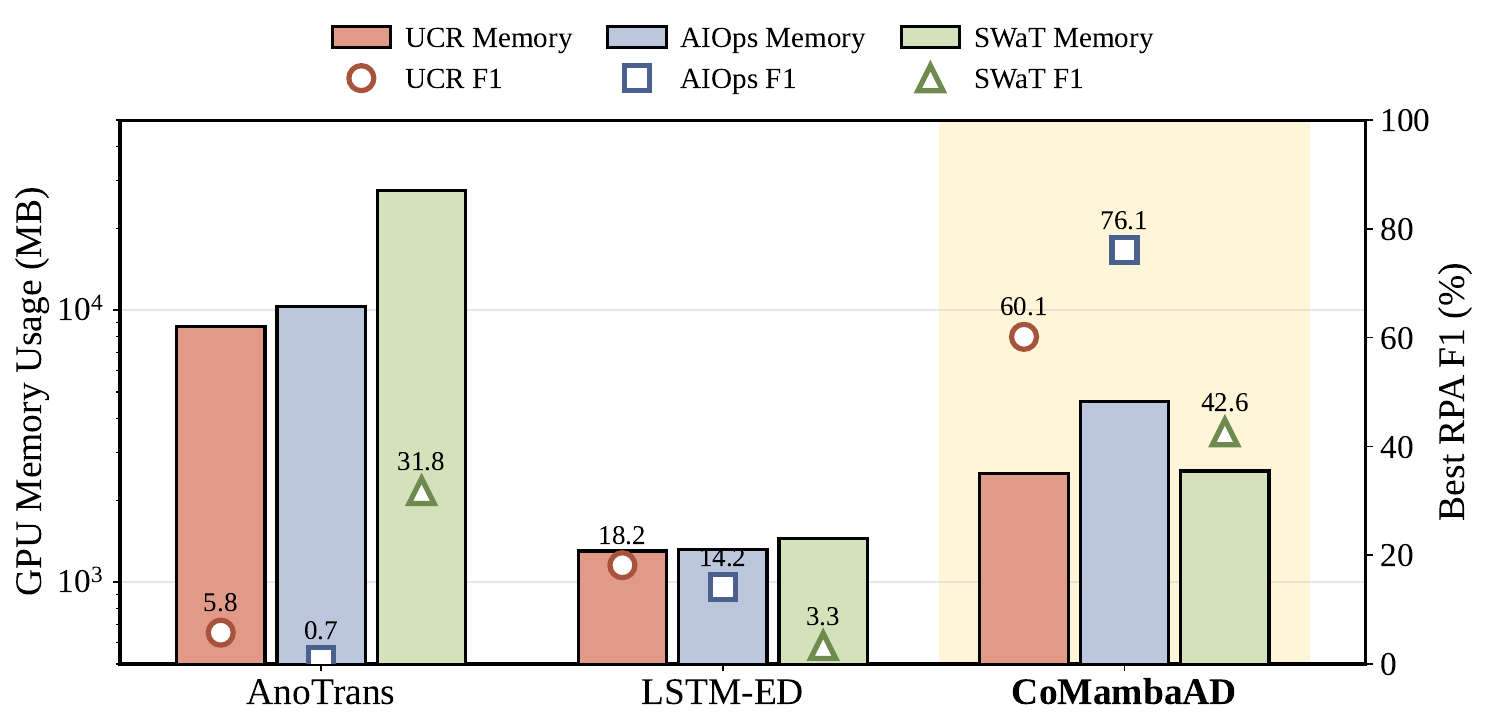}
    \caption{Peak GPU memory and Best RPA-F1 on representative datasets. Bars show memory usage on a logarithmic scale, and lines show Best RPA-F1; lower memory and higher F1 are preferred.}
    \label{fig_efficiency_main}
\end{figure}

\noindent\textbf{Computational Efficiency.}
Figure~\ref{fig_efficiency_main} compares peak GPU memory and Best RPA-F1 on UCR, AIOps, and SWaT. \ourmethod{} achieves the highest F1 on all three datasets (60.1\%, 76.1\%, and 42.6\%), outperforming the stronger of the two displayed baselines by 41.9, 61.9, and 10.8, respectively. 
Although LSTM-ED uses less memory, \ourmethod{} does not exceed 4.6K MB and reduces peak memory by 55.3--90.5\% relative to AnoTrans, demonstrating a favorable effectiveness--memory trade-off. 
Additional inference-time and GPU-memory scaling results are provided in Supplementary Material, Sec.~E.

\begin{figure}[t]
    \centering
    \subfigure[AIOps]{
        \includegraphics[width=\linewidth]{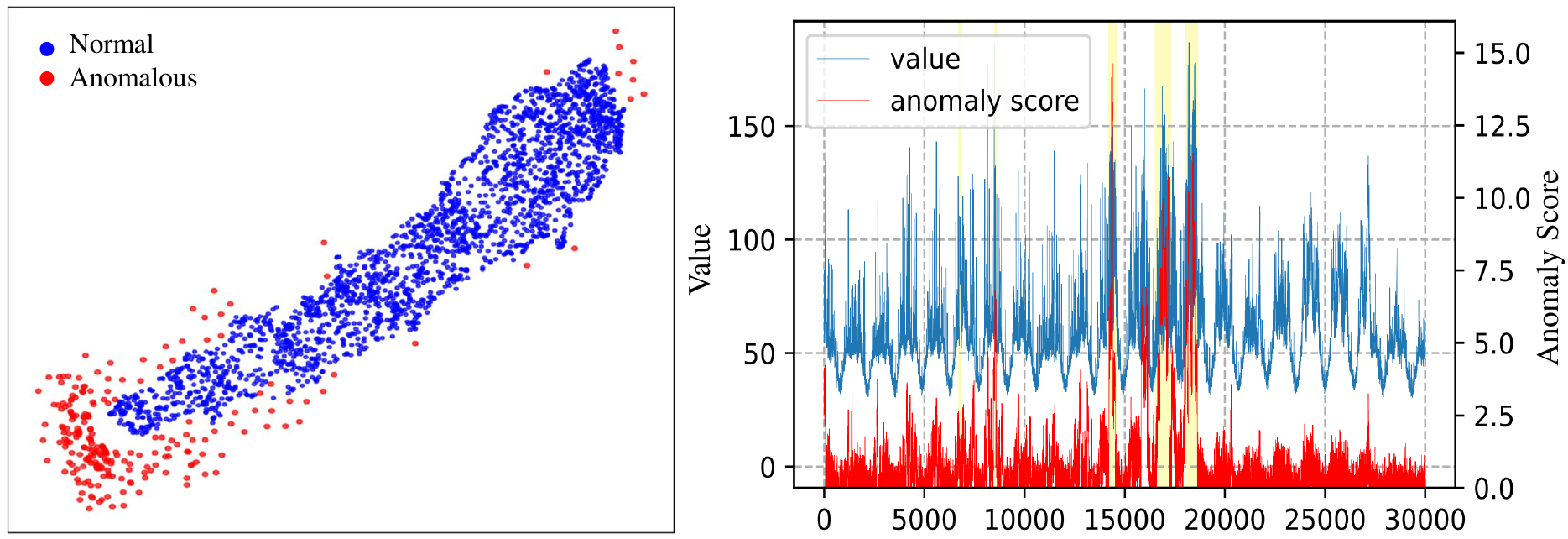}}
    \\
    \subfigure[SMD]{
        \includegraphics[width=\linewidth]{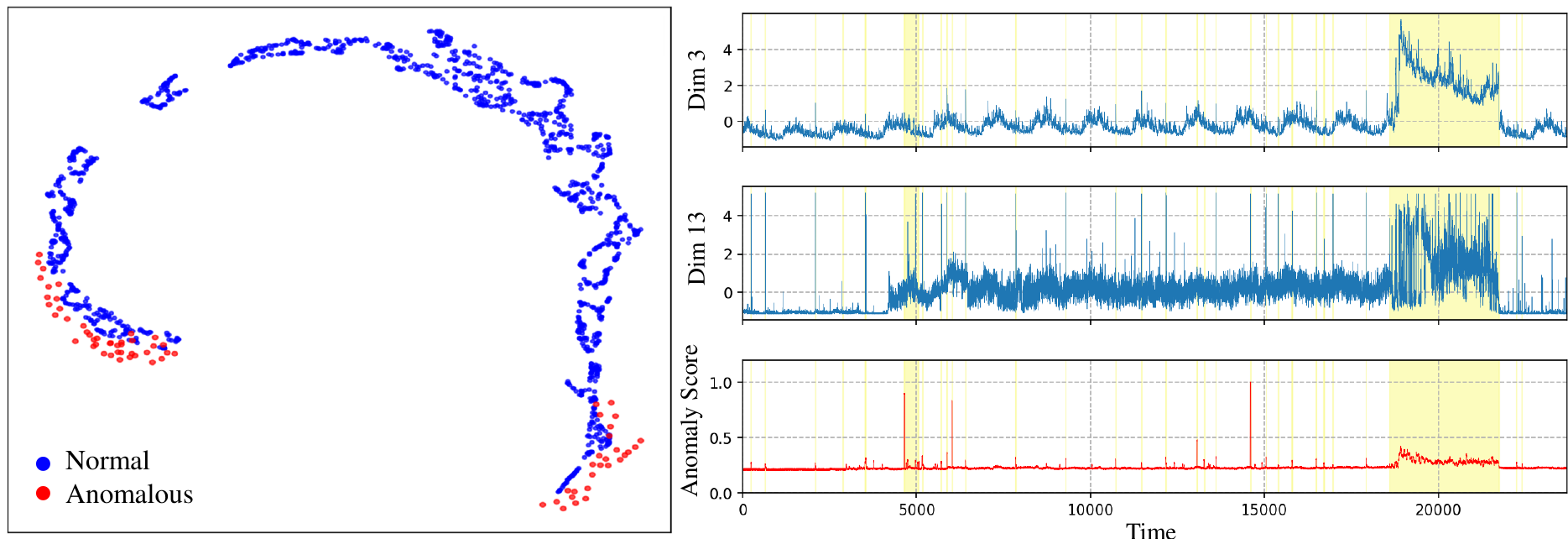}}
    \caption{Qualitative analysis on (a) univariate AIOps and (b) multivariate SMD. In each subfigure, the left panel shows the UMAP projection, while the right panel shows representative observations and anomaly scores. Blue and red points denote normal and anomalous windows, respectively; yellow regions mark ground-truth anomalies, and red curves show anomaly scores.}
    \label{fig_umap_main}
\end{figure}

\begin{table}[htbp]
\centering
{\small
\setlength{\tabcolsep}{1mm}
\begin{tabular}{@{}lccc@{}}
\toprule
\textbf{Variant}
& \makecell{\textbf{Best RPA-F1}}
& \makecell{\textbf{VUS-ROC}}
& \makecell{\textbf{VUS-PR}} \\
\midrule
\multicolumn{4}{@{}l}{\textit{Component and integration}} \\
SSD Only                         & 67.37 & 91.87 & 68.73       \\
Ex-Conv Only                     & 68.83 & \textbf{92.16} & 68.50       \\
SSD$\rightarrow$TCN              & 66.83 & 91.75 & 68.68       \\
Ex-Conv$\rightarrow$SSD          & 69.17 & 92.12 & 68.73       \\
SSD$\parallel$Ex-Conv            & 70.09 & 91.54 & 68.68       \\
\midrule
\multicolumn{4}{@{}l}{\textit{AECR bottleneck}} \\
Direct Reconstruction            & 61.67 & 91.86 & 68.57       \\
AECR+Skip                         & 65.56 & 91.76 & 68.38      \\
\midrule
\multicolumn{4}{@{}l}{\textit{Feature-boundary condition}} \\
Zero Padding                      & 71.82 & 91.85 & 68.36      \\
\midrule
\multicolumn{4}{@{}l}{\textit{Ex-Conv design ($6\times$Conv2d unless noted)}} \\
$2\times$Conv2d, $W=(8,16)$      & 65.13 & 92.02 & 68.42       \\
$W=(32,32), Ch=2$                 & 68.44 & 92.07 & 68.41       \\
$W=(8,16), Ch=5$                  & 68.76 & 92.03 & 68.38       \\
$W=(8,16), Ch=2$                  & 71.50 & 90.83 & \textbf{71.97}       \\
\midrule
\textbf{\ourmethod{} (Full)}
& \textbf{72.03} & 90.97 & 71.95       \\
\bottomrule
\end{tabular}
}
\caption{Macro-averaged ablations over six datasets (\%). Dataset results are five-seed means.}
\label{tab_ablation_final}
\end{table}

\noindent\textbf{Qualitative Analysis.}
Figure~\ref{fig_umap_main} provides complementary views of latent
representations and detection responses on the univariate AIOps and multivariate SMD datasets. 
Anomalous windows tend to occupy peripheral or distinct regions in the UMAP projections, while the corresponding traces show elevated scores around representative ground-truth anomaly intervals. 
Together, the two views suggest that \ourmethod{} separates anomalous patterns from normal ones in the learned representation space and assigns higher scores near labeled anomaly intervals in both univariate and multivariate data.
Additional UMAP projections and detection examples are provided in Supplementary Material, Sec.~F.

\subsection{Ablation Experiment \label{sec_ablation_exp}}
Table~\ref{tab_ablation_final} evaluates component integration, the AECR bottleneck, the feature-boundary condition, and representative Ex-Conv configurations. The full model achieves the highest macro-averaged Best RPA-F1 (72.03\%) and essentially matches the best VUS-PR (71.95\% vs. 71.97\%), while Ex-Conv Only attains the highest VUS-ROC (92.16\%). Compared with parallel and reversed integration, the proposed SSD$\rightarrow$Ex-Conv order improves Best RPA-F1 by 1.94 and 2.86 percentage points and VUS-PR by 3.27 and 3.22 points, respectively. Direct reconstruction and AECR+Skip reduce Best RPA-F1 by 10.36 and 6.47 points, confirming the benefit of the no-bypass compact bottleneck. Replacing circular expansion with zero padding decreases VUS-PR by 3.59 points while changing Best RPA-F1 by only 0.21 points.

Within Ex-Conv, increasing the number of Conv2d layers from two to six under $W=(8,16)$ improves Best RPA-F1 by 6.37 points and VUS-PR by 3.55 points. Under the six-layer design, enlarging the feature width to $W=(32,32)$ or the internal channels to $Ch=5$ lowers Best RPA-F1 by 3.06 and 2.74 points and VUS-PR by 3.56 and 3.59 points, respectively, supporting the compact $W=(8,16),Ch=2$ configuration. Complete per-dataset design ablations and hyperparameter sensitivity results are provided in Supplementary Material, Sec.~D.

\section{Conclusion}
This paper presented \ourmethod{}, a reconstruction-based TSAD framework that couples global temporal modeling with local temporal--feature refinement. MSTF applies SSD before Ex-Conv so that multiscale neighborhoods are refined after sequence-wide contextualization, while AECR enforces reconstruction through a compact latent bottleneck without a skip bypass. We characterize this sequential dependency, the parameter and computation costs of Ex-Conv, and the local rank constraint of AECR. Against 27 baselines on six datasets, \ourmethod{} ranks first in macro-averaged Best RPA-F1 and VUS-PR and second in VUS-ROC. Ablations confirm the contributions of sequential integration, AECR, and the compact Ex-Conv design. These results support globally contextualized local refinement as an effective design for unsupervised TSAD.
Future work will investigate adaptive latent-feature neighborhoods and the conditions under which bottleneck reconstruction is less effective.

\bibliography{aaai2027}

\newpage
\appendix
\setcounter{secnumdepth}{2}

\section{Methodology Details}
\label{appendix_1}
This appendix provides implementation-oriented pseudocode for Ex-Conv and the complete training procedure.

\subsection{Expanded Convolution}
Algorithm~\ref{algorithm_1} implements the $K$-branch formulation in the main paper. The middle Conv2d uses length-preserving temporal padding and no additional feature-axis padding after circular expansion.

\begin{algorithm}[htb]
\caption{Expanded Convolution (Ex-Conv)}
\label{algorithm_1}
\raggedright
\textbf{Input}: SSD features $M\in\mathbb{R}^{B\times L\times D_p}$\\
\textbf{Parameters}: branch kernels $\{(H_k,W_k)\}_{k=1}^{K}$, internal channels $\{C_k\}_{k=1}^{K}$, fusion kernel $Q$, dropout rate $\rho$\\
\textbf{Output}: refined features $E\in\mathbb{R}^{B\times L\times D_p}$
\begin{algorithmic}[1]
\FOR{$k=1,\ldots,K$}
\STATE $\widetilde M^{(k)}\gets\operatorname{CircPad}_{f}(M,W_k-1)$
\STATE $U^{(k)}\gets\operatorname{reshape}(\widetilde M^{(k)},[B,1,L,D_p+W_k-1])$
\STATE $U^{(k)}\gets\operatorname{ReLU}(\operatorname{Conv2d}^{1\times1}_{1\rightarrow C_k}(U^{(k)}))$
\STATE $U^{(k)}\gets\operatorname{Conv2d}^{H_k\times W_k}_{C_k\rightarrow C_k}(U^{(k)})$
\STATE $U^{(k)}\gets\operatorname{Dropout}(\operatorname{LeakyReLU}(U^{(k)}),\rho)$
\STATE $E^{(k)}\gets\operatorname{reshape}(\operatorname{Conv2d}^{1\times1}_{C_k\rightarrow1}(U^{(k)}),[B,L,D_p])$
\ENDFOR
\STATE $E_{\mathrm{cat}}\gets\operatorname{Concat}_{f}(E^{(1)},\ldots,E^{(K)})$
\STATE $V\gets\operatorname{transpose}(E_{\mathrm{cat}},1,2)$
\STATE $V\gets\operatorname{Conv1d}^{Q}_{KD_p\rightarrow D_p}(V)$
\STATE $E\gets\operatorname{transpose}(V,1,2)+M$
\STATE \textbf{return} $E$
\end{algorithmic}
\end{algorithm}

\subsection{Training Procedure}
The complete unsupervised training procedure is summarized in Algorithm~\ref{algorithm_2}.

\begin{algorithm}[htb]
\caption{CoMambaAD Training}
\label{algorithm_2}
\raggedright
\textbf{Parameter}: batch size $B$, window size $L$, time-series dimension $D$, projection dimension $D_p$, bottleneck length $L_r$, bottleneck feature dimension $C_r$, learning rate $\eta$, model weights $\theta$, total epochs $T$, MSE loss $\mathcal{L}$\\
\textbf{Input}: time-series dataset $\{X_i\}_{i=1}^N$\\
\begin{algorithmic}[1]
\STATE Initialize model $M$ with weights $\theta$
\STATE Initialize Adam with learning rate $\eta$
\FOR{$epoch=1,2,\ldots,T$}
\STATE Shuffle the training data
\FOR{\textbf{each} batch $X_i$ of size $B$}
\STATE $P_i=\operatorname{Linear}(X_i)\in\mathbb{R}^{L\times D_p}$
\STATE $M_i=\operatorname{SSD}(P_i)\in\mathbb{R}^{L\times D_p}$
\STATE $E_i=\operatorname{ExConv}(M_i)\in\mathbb{R}^{L\times D_p}$
\STATE $Z_i=\operatorname{DownSampling}(E_i)\in\mathbb{R}^{L_r\times C_r}$
\STATE $\hat E_i=\operatorname{UpSampling}(Z_i)\in\mathbb{R}^{L\times D_p}$
\STATE $\hat M_i=\operatorname{SSD}(\hat E_i)\in\mathbb{R}^{L\times D_p}$
\STATE $\hat P_i=\operatorname{ExConv}(\hat M_i)\in\mathbb{R}^{L\times D_p}$
\STATE $\hat X_i=\operatorname{Linear}(\hat P_i)\in\mathbb{R}^{L\times D}$
\STATE $\mathcal{L}=\frac{1}{B L}\sum_{i=1}^{B}\sum_{j=1}^{L}\lVert X_{ij}-\hat X_{ij}\rVert_2^2$
\STATE Update $\theta$ using $\nabla_\theta\mathcal{L}$
\ENDFOR
\ENDFOR
\STATE \textbf{return} trained model $M$
\end{algorithmic}
\end{algorithm}

\section{Experiment Setup Details}
\label{appendix_2}
\subsection{Dataset Statistics}
Table~\ref{dataset_info} summarizes the six datasets after sliding-window segmentation, including their dimensionalities, split sizes, window settings, and anomaly ratios.
\begin{table*}[!t]
\centering
{\small
\setlength{\tabcolsep}{2mm}
\begin{tabular}{@{}lcccccc@{}}
\toprule
 & \textbf{UCR} & \textbf{AIOps} & \textbf{SWaT} & \textbf{SMD} & \textbf{Exathlon} & \textbf{ESA}\\
\midrule
Subdatasets & 250 & 29 & 1 & 28 & 8 & 1\\
Dimensions & 1 & 1 & 51 & 38 & 19 & 6\\
Window size & 32 & 16 & 256 & 16 & 512 & 64\\
Time step & 16 & 16 & 256 & 16 & 512 & 64\\
Training & 264762 & 150186 & 1172 & 35399 & 133 & 153420\\
Validation & 66321 & 37555 & 293 & 8863 & 36 & 38355\\
Testing & 877855 & 182414 & 1757 & 44263 & 98 & 191774\\
\midrule
Test anomaly ratio & 0.56\% & 2.88\% & 8.40\% & 2.70\% & 31.17\% & 0.79\%\\
Train anomaly ratio & 0\% & 3.23\% & 0\% & 0\% & 0\% & 0.61\%\\
\bottomrule
\end{tabular}
}
\caption{Statistics of the six TSAD datasets after sliding-window segmentation.}
\label{dataset_info}
\end{table*}

\subsection{Implementation Details}
At the initial linear projection layer, weights are initialized using the Xavier normal distribution with the standard deviation scaled to 0.3 times the default value, and all bias terms are set to zero.
Given the relatively low parameter count in convolutional blocks, a dropout rate of 0.1 is applied to the Ex-Conv layers. 
We use the Adam optimizer with a learning rate of 3e-4, weight decay of 5e-3, and coefficients $\beta_1 = 0.9$, $\beta_2 = 0.99$.
Following prior work~\cite{wang2024cutaddpaste,mou2026roca}, we use the Best RPA-F1 over the possible threshold range. 
For UCR, each test time-series subdataset contains one annotated anomaly segment. To reduce evaluation cost, we adopt a maximum-score decision rule, marking the highest-scoring location(s) as anomalous. 
For the remaining datasets, raw anomaly scores are standardized using Z-scores, and we report the Best RPA-F1 over $\tau\in[-3,3]$ with a step size of $0.01$. 
The implementation is based on PyTorch 2.3.1, Merlion 1.1.1, and mamba-ssm 2.2.4. All experiments are conducted on a single NVIDIA Tesla V100 32GB GPU.

\noindent\textbf{Hyperparameter details.}
Table~\ref{hyperparameters} summarizes the model and optimization settings used for each dataset.
\begin{table*}[!t]
\centering
{\small
\setlength{\tabcolsep}{2mm}
\begin{tabular}{@{}lcccccc@{}}
\toprule
 & \textbf{UCR} & \textbf{AIOps} & \textbf{SWaT} & \textbf{SMD} & \textbf{Exathlon} & \textbf{ESA} \\
\midrule
d\_model          & 128  & 128  & 128 & 128 & 128 & 128 \\
expand             & 2    & 2    & 2   & 2   & 2   & 2   \\
d\_state          & 64   & 64   & 64  & 64  & 64  & 64  \\
headdim           & 32   & 32   & 32  & 32  & 32  & 32  \\
chunk\_size       & 16   & 16   & 16  & 16  & 16  & 16  \\
ExConv\_channel   & 2    & 2    & 2   & 5   & 1   & 2   \\
ExConvH           & (5,9)& (5,9)& (17,17)& (5,9)& (5,9)& (5,9) \\
ExConvW           & (8,16)& (8,16)& (32,32)& (8,16)& (8,16)& (8,16) \\
BottleNeckD       & 1    & 1    & 1   & 1   & 1   & 1   \\
BottleNeckLen     & 4    & 8    & 4   & 8   & 16  & 4   \\
input\_channels   & 1    & 1    & 51  & 38  & 19  & 6   \\
output\_channels  & 1    & 1    & 51  & 38  & 19  & 6   \\
window\_size      & 32   & 16   & 256 & 16  & 512 & 64  \\
time\_step        & 16   & 16   & 256 & 16  & 512 & 64  \\
num\_epoch        & 500  & 100  & 50  & 50  & 50  & 50  \\
lr                & 0.0003 & 0.0003 & 0.0003 & 0.0003 & 0.0003 & 0.0003 \\
batch\_size       & 1024 & 512  & 512 & 64  & 64  & 512 \\
\bottomrule
\end{tabular}
}
\caption{Hyperparameters used for the six evaluation datasets.}
\label{hyperparameters}
\end{table*}

\begin{itemize}
  \item \texttt{d\_model} is the model width $D_p$, while \texttt{expand} is the factor $e$ defining $d_{\mathrm{ssm}}=eD_p$. With $D_p=128$, $e=2$, and \texttt{headdim} $=d_h=32$, the implementation uses $d_{\mathrm{ssm}}=256$ and $N_h=8$ heads.
  \item \texttt{d\_state}, \texttt{headdim}, and \texttt{chunk\_size} denote the state dimension, head dimension, and SSD chunk size, respectively.
  \item \texttt{ExConv\_channel} specifies the number of channels expanded by the $1 \times 1$ convolution.
  \item \texttt{ExConvH} and \texttt{ExConvW} refer to the first and second dimension sizes of the two 2D convolution kernels in the Ex-Conv module, respectively. In the main text, \texttt{ExConvH} is denoted as $H$, and \texttt{ExConvW} as $W$.
  \item \texttt{BottleNeckD} specifies the bottleneck feature dimension $C_r$, while \texttt{BottleNeckLen} specifies the temporal downsampling factor $s=L/L_r$.
  \item \texttt{in\_channels} and \texttt{output\_channels} represent the feature dimensions of the time series sample.
  \item \texttt{window\_size} is the length of the time window, denoted as $L$ in the text.
  \item \texttt{time\_step}, denoted as $\delta$, is the step size for the sliding window.
  \item \texttt{lr} stands for the learning rate, and \texttt{batch\_size} is the number of samples fed into the model during each training iteration.
  \item \texttt{num\_epoch} represents the total number of training passes over the entire sub-dataset.
\end{itemize}

\section{Full Results with Standard Deviations}
\label{appendix_full_results}
Tables~\ref{tab:full_rpa_f1}, \ref{tab:full_vus_roc}, and \ref{tab:full_vus_pr} report Best RPA-F1, VUS-ROC, and VUS-PR, respectively, using the same records as the main table. They provide two-decimal mean$\pm$standard-deviation results and the macro-average of the six dataset means.

\begin{table*}[!t]
\centering
{\small
\setlength{\tabcolsep}{1.3mm}
\renewcommand{\arraystretch}{1.0}
\begin{tabular}{@{}lccccccc@{}}
\toprule
Method & AIOps & UCR & Exathlon & SMD & ESA & SWaT & Avg. \\
\midrule
IF & $3.88\pm0.11$ & $4.48\pm0.58$ & $16.92\pm0.79$ & $6.02\pm0.21$ & $0.09\pm0.00$ & $13.33\pm2.32$ & $7.45$ \\
DAMP & $0.11$ & $32.26$ & $1.82$ & $4.29$ & $0.09$ & $0.70$ & $6.55$ \\
RAS & $5.37\pm0.96$ & $0.56\pm0.67$ & $14.42\pm1.81$ & $8.66\pm1.27$ & $1.74\pm0.78$ & $9.58\pm2.26$ & $6.72$ \\
\midrule
LSTM-ED & $14.16\pm0.78$ & $18.16\pm0.46$ & $24.55\pm1.02$ & $30.87\pm0.55$ & $47.59\pm1.68$ & $3.33\pm3.04$ & $23.11$ \\
Deep SVDD & $23.44\pm9.99$ & $48.41\pm2.84$ & $33.01\pm5.44$ & $48.20\pm3.47$ & $4.05\pm0.73$ & $9.71\pm6.86$ & $27.80$ \\
AOC & $38.91\pm7.00$ & $20.82\pm0.51$ & $35.49\pm0.66$ & $60.74\pm0.36$ & $55.07\pm3.76$ & $27.59\pm0.00$ & $39.77$ \\
TCC & $3.02\pm1.13$ & $0.53\pm0.05$ & $13.20\pm2.23$ & $9.25\pm2.30$ & $12.28\pm15.50$ & $11.18\pm8.07$ & $8.24$ \\
AnoTrans & $0.70\pm0.81$ & $5.76\pm3.34$ & $6.65\pm8.13$ & $17.41\pm8.16$ & $1.13\pm0.13$ & $31.82\pm0.51$ & $10.58$ \\
MTSCAD & $43.82\pm0.41$ & $10.14\pm1.18$ & $27.17\pm1.14$ & $51.89\pm0.89$ & $51.64\pm6.50$ & $19.74\pm0.46$ & $34.07$ \\
TranAD & $8.57\pm0.05$ & $6.79\pm0.99$ & $36.82\pm5.30$ & $55.31\pm1.89$ & $60.00\pm0.00$ & $23.73\pm0.00$ & $31.87$ \\
RedLamp & $23.67\pm0.27$ & $1.43\pm0.11$ & $69.78\pm1.08$ & $54.97\pm1.03$ & $39.18\pm1.83$ & $27.61\pm0.05$ & $36.11$ \\
CAP & $\mathbf{77.69\pm0.75}$ & $\mathbf{68.83\pm2.16}$ & $50.52\pm1.90$ & $8.94\pm5.53$ & $5.91\pm9.76$ & $\mathbf{45.73\pm5.58}$ & $42.94$ \\
SHUE & $12.54\pm2.40$ & $9.84\pm1.07$ & $12.20\pm1.24$ & $20.76\pm3.66$ & $15.48\pm2.58$ & $29.26\pm3.25$ & $16.68$ \\
D3R & $9.15\pm1.31$ & $0.11\pm0.01$ & $3.93\pm3.15$ & $49.95\pm0.27$ & $\mathbf{88.88\pm0.91}$ & $3.82\pm0.00$ & $25.97$ \\
CATCH & $1.97\pm0.07$ & $0.16\pm0.00$ & $10.44\pm0.41$ & $5.31\pm0.30$ & $0.36\pm0.12$ & $5.26\pm0.09$ & $3.92$ \\
MtsCID & $7.34\pm0.21$ & $0.43\pm0.01$ & $21.60\pm0.42$ & $9.86\pm0.31$ & $2.44\pm0.77$ & $5.39\pm0.03$ & $7.84$ \\
COUTA & $1.63\pm0.11$ & $16.24\pm1.60$ & $13.98\pm1.28$ & $4.33\pm0.63$ & $0.64\pm0.15$ & $1.04\pm0.16$ & $6.31$ \\
DCDetector & $7.33\pm0.00$ & $0.38\pm0.00$ & $22.10\pm0.00$ & $9.75\pm0.00$ & $0.06\pm0.00$ & $1.74\pm0.00$ & $6.89$ \\
OMNI & $8.53\pm0.00$ & $0.81\pm0.00$ & $12.16\pm0.25$ & $3.50\pm0.01$ & $0.18\pm0.00$ & $3.82\pm0.00$ & $4.83$ \\
GDN3 & -- & -- & $1.52\pm0.58$ & $15.44\pm2.21$ & $3.67\pm3.70$ & $1.33\pm1.52$ & -- \\
PatchTST & $55.01\pm0.14$ & $1.55\pm0.05$ & $49.58\pm1.84$ & $58.37\pm0.23$ & $64.29\pm0.00$ & $30.71\pm1.01$ & $43.25$ \\
TimesNet & $54.15\pm1.21$ & $3.57\pm0.25$ & $52.45\pm1.00$ & $55.49\pm0.73$ & $64.29\pm0.00$ & $42.31\pm2.68$ & $45.38$ \\
TSLANet & $33.05\pm0.27$ & $2.03\pm0.02$ & $40.43\pm2.07$ & $33.69\pm0.59$ & $53.50\pm0.94$ & $41.11\pm0.78$ & $33.97$ \\
\midrule
MixMamba & $16.75\pm0.19$ & $12.78\pm0.69$ & $31.84\pm0.55$ & $27.84\pm0.19$ & $25.56\pm6.68$ & $2.46\pm0.05$ & $19.54$ \\
MambaAD & $61.44\pm2.40$ & $3.53\pm0.10$ & $\underline{73.05\pm0.47}$ & $\underline{74.96\pm0.13}$ & $63.06\pm8.31$ & $25.81$ & $\underline{50.31}$ \\
MemMambaAD & $19.63\pm2.15$ & $11.52\pm0.39$ & $53.80\pm0.04$ & $20.04\pm1.25$ & $37.87\pm15.72$ & $31.44\pm0.98$ & $29.05$ \\
MOC & $55.64\pm3.33$ & $6.74\pm2.13$ & $38.09\pm3.74$ & $38.56\pm12.22$ & $2.99\pm2.71$ & $26.97\pm1.09$ & $28.17$ \\
\midrule
\textbf{\ourmethod{}} & $\underline{76.13\pm0.53}$ & $\underline{60.15\pm1.09}$ & $\mathbf{96.67\pm0.00}$ & $\mathbf{75.02\pm0.20}$ & $\underline{81.61\pm7.58}$ & $\underline{42.61\pm1.50}$ & $\mathbf{72.03}$ \\
\bottomrule
\end{tabular}
}
\caption{Full Best RPA-F1 results (\%). Entries report mean$\pm$standard deviation when available; Avg. is the macro-average of six dataset means. GDN3 lacks univariate results and thus has no average. Best/second-best means are bold/underlined.}
\label{tab:full_rpa_f1}
\end{table*}

\begin{table*}[!t]
\centering
{\small
\setlength{\tabcolsep}{1.3mm}
\renewcommand{\arraystretch}{1.0}
\begin{tabular}{@{}lccccccc@{}}
\toprule
Method & AIOps & UCR & Exathlon & SMD & ESA & SWaT & Avg. \\
\midrule
IF & $87.29\pm0.21$ & $54.12\pm0.10$ & $84.02\pm0.37$ & $88.11\pm0.30$ & $99.40\pm0.03$ & $70.32\pm1.04$ & $80.54$ \\
DAMP & $51.02$ & $71.90$ & $52.04$ & $50.72$ & $50.34$ & $27.22$ & $50.54$ \\
RAS & $83.30\pm0.37$ & $70.13\pm0.15$ & $83.17\pm1.15$ & $73.92\pm0.89$ & $87.66\pm0.38$ & $54.30\pm0.27$ & $75.41$ \\
\midrule
LSTM-ED & $78.41\pm0.77$ & $50.87\pm0.20$ & $69.35\pm1.41$ & $85.60\pm0.09$ & $94.92\pm0.41$ & $63.27\pm1.66$ & $73.74$ \\
Deep SVDD & $77.16\pm4.27$ & $71.54\pm0.26$ & $87.82\pm0.92$ & $94.72\pm0.59$ & $96.26\pm3.78$ & $62.41\pm18.52$ & $81.65$ \\
AOC & $87.46\pm8.77$ & $69.91\pm11.00$ & $91.85\pm4.47$ & $96.48\pm3.34$ & $97.23\pm0.00$ & $64.45\pm0.00$ & $84.56$ \\
TCC & $70.50\pm13.38$ & $70.61\pm9.42$ & $85.27\pm4.74$ & $77.35\pm7.85$ & $81.23\pm0.00$ & $65.73\pm0.00$ & $75.12$ \\
AnoTrans & $85.34\pm7.98$ & $83.88\pm11.11$ & $96.64\pm0.97$ & $92.71\pm3.73$ & $49.26\pm0.00$ & $77.02\pm0.00$ & $80.81$ \\
MTSCAD & $76.40\pm5.03$ & $61.26\pm12.89$ & $73.44\pm11.12$ & $74.31\pm7.05$ & $91.45\pm0.00$ & $49.90\pm0.00$ & $71.13$ \\
TranAD & $83.49\pm0.19$ & $63.06\pm0.11$ & $86.31\pm0.21$ & $90.86\pm0.35$ & $\mathbf{99.91\pm0.03}$ & $68.52\pm0.69$ & $82.02$ \\
RedLamp & $95.72\pm3.22$ & $69.90\pm9.67$ & $99.23\pm0.43$ & $99.29\pm0.65$ & $98.25\pm0.00$ & $59.03\pm0.00$ & $86.90$ \\
CAP & $95.10\pm3.71$ & $77.10\pm10.31$ & $94.22\pm3.70$ & $83.97\pm11.57$ & $90.05\pm0.00$ & $73.44\pm0.00$ & $85.65$ \\
SHUE & $85.56\pm0.61$ & $69.94\pm0.26$ & $85.73\pm0.73$ & $88.05\pm0.23$ & $\underline{99.47\pm0.37}$ & $89.46\pm0.43$ & $86.37$ \\
D3R & $81.34\pm0.80$ & $51.76\pm0.20$ & $65.86\pm3.19$ & $80.06\pm0.83$ & $74.21\pm6.47$ & $67.11\pm8.70$ & $70.06$ \\
CATCH & $92.08\pm0.02$ & $78.84\pm0.02$ & $96.31\pm0.02$ & $88.96\pm0.04$ & $82.34\pm0.09$ & $84.04\pm0.02$ & $87.09$ \\
MtsCID & $90.34\pm1.20$ & $76.79\pm1.54$ & $94.30\pm0.11$ & $77.74\pm0.19$ & $54.75\pm0.73$ & $56.76\pm0.03$ & $75.11$ \\
COUTA & $64.94\pm1.04$ & $54.70\pm0.21$ & $89.15\pm1.16$ & $78.35\pm2.39$ & $82.75\pm0.65$ & $39.75\pm3.34$ & $68.27$ \\
DCDetector & $80.74\pm0.00$ & $60.87\pm0.00$ & $94.34\pm0.00$ & $77.36\pm0.00$ & $50.31\pm0.00$ & $57.26\pm0.00$ & $70.15$ \\
OMNI & $85.55\pm0.02$ & $76.45\pm0.01$ & $75.50\pm1.24$ & $52.48\pm0.20$ & $47.20\pm0.00$ & $52.46\pm0.00$ & $64.94$ \\
GDN3 & -- & -- & $58.05\pm3.31$ & $73.97\pm2.59$ & $25.18\pm21.82$ & $43.30\pm15.91$ & -- \\
PatchTST & $\mathbf{99.51\pm0.38}$ & $77.40\pm10.22$ & $92.67\pm3.69$ & $\mathbf{99.75\pm0.23}$ & $63.41\pm0.00$ & $67.53\pm0.00$ & $83.38$ \\
TimesNet & $\underline{99.50\pm0.46}$ & $\underline{90.95\pm5.69}$ & $95.04\pm3.01$ & $\underline{99.69\pm0.24}$ & $66.11\pm0.00$ & $69.30\pm0.00$ & $86.77$ \\
TSLANet & $99.16\pm0.42$ & $77.89\pm7.88$ & $92.76\pm3.16$ & $99.44\pm0.36$ & $63.70\pm0.00$ & $88.32\pm0.00$ & $86.88$ \\
\midrule
MixMamba & $75.70\pm6.97$ & $62.49\pm7.82$ & $73.71\pm7.91$ & $68.06\pm14.87$ & $91.22\pm0.00$ & $54.20\pm0.00$ & $70.90$ \\
MambaAD & $93.74\pm0.41$ & $60.37\pm0.36$ & $94.34\pm0.82$ & $93.71\pm0.06$ & $98.20\pm0.53$ & $55.15\pm0.15$ & $82.58$ \\
MemMambaAD & $96.01\pm0.50$ & $90.24\pm0.41$ & $\underline{99.50\pm0.08}$ & $95.54\pm0.46$ & $80.02\pm16.57$ & $\underline{91.97\pm0.73}$ & $\mathbf{92.21}$ \\
MOC & $92.03\pm1.01$ & $68.19\pm0.15$ & $89.71\pm0.71$ & $86.45\pm0.91$ & $79.72\pm14.23$ & $73.58\pm5.93$ & $81.61$ \\
\midrule
\textbf{\ourmethod{}} & $92.37\pm0.17$ & $\mathbf{99.19\pm0.26}$ & $\mathbf{99.94\pm0.00}$ & $93.25\pm0.11$ & $67.78\pm0.71$ & $\mathbf{93.27\pm0.11}$ & $\underline{90.97}$ \\
\bottomrule
\end{tabular}
}
\caption{Full VUS-ROC results (\%). Entries report mean$\pm$standard deviation when available; Avg. is the macro-average of six dataset means. GDN3 lacks univariate results and thus has no average. Best/second-best means are bold/underlined.}
\label{tab:full_vus_roc}
\end{table*}

\begin{table*}[!t]
\centering
{\small
\setlength{\tabcolsep}{1.3mm}
\renewcommand{\arraystretch}{1.0}
\begin{tabular}{@{}lccccccc@{}}
\toprule
Method & AIOps & UCR & Exathlon & SMD & ESA & SWaT & Avg. \\
\midrule
IF & $23.27\pm0.28$ & $3.37\pm0.02$ & $33.87\pm0.58$ & $42.00\pm0.81$ & $64.73\pm1.37$ & $51.10\pm1.07$ & $36.39$ \\
DAMP & $4.87$ & $22.62$ & $6.58$ & $8.08$ & $0.92$ & $10.82$ & $8.98$ \\
RAS & $23.02\pm0.79$ & $6.82\pm0.20$ & $32.48\pm3.74$ & $18.12\pm0.94$ & $7.85\pm0.46$ & $13.85\pm0.09$ & $17.02$ \\
\midrule
LSTM-ED & $21.09\pm0.15$ & $2.91\pm0.01$ & $20.07\pm1.07$ & $47.96\pm0.47$ & $65.67\pm0.41$ & $45.06\pm1.28$ & $33.79$ \\
Deep SVDD & $22.82\pm4.37$ & $11.78\pm0.50$ & $47.25\pm2.28$ & $62.59\pm2.10$ & $41.39\pm9.44$ & $26.89\pm14.85$ & $35.45$ \\
AOC & $37.08\pm21.99$ & $10.91\pm12.88$ & $55.67\pm11.86$ & $75.03\pm14.66$ & $66.42\pm0.00$ & $44.46\pm0.00$ & $48.26$ \\
TCC & $15.15\pm12.67$ & $10.43\pm11.67$ & $36.80\pm10.63$ & $29.33\pm12.70$ & $26.82\pm0.00$ & $40.50\pm0.00$ & $26.50$ \\
AnoTrans & $69.05\pm20.67$ & $33.66\pm26.17$ & $93.57\pm3.20$ & $68.39\pm20.53$ & $1.02\pm0.00$ & $34.34\pm0.00$ & $50.00$ \\
MTSCAD & $12.48\pm9.09$ & $5.30\pm6.92$ & $28.46\pm12.61$ & $19.30\pm10.34$ & $10.78\pm0.00$ & $13.78\pm0.00$ & $15.02$ \\
TranAD & $25.11\pm0.38$ & $5.27\pm0.09$ & $34.43\pm0.99$ & $51.71\pm0.41$ & $\mathbf{92.94\pm0.45}$ & $48.72\pm0.48$ & $43.03$ \\
RedLamp & $74.24\pm12.90$ & $12.14\pm12.49$ & $98.01\pm1.54$ & $95.22\pm5.03$ & $70.27\pm0.00$ & $40.38\pm0.00$ & $65.04$ \\
CAP & $69.05\pm14.05$ & $21.17\pm17.42$ & $67.85\pm13.19$ & $44.44\pm19.22$ & $58.99\pm0.00$ & $58.86\pm0.00$ & $53.39$ \\
SHUE & $33.23\pm0.62$ & $7.74\pm0.10$ & $37.86\pm1.47$ & $47.43\pm0.40$ & $\underline{74.35\pm8.03}$ & $68.61\pm1.47$ & $44.87$ \\
D3R & $14.30\pm0.81$ & $2.93\pm0.12$ & $13.86\pm0.98$ & $46.47\pm0.73$ & $25.68\pm6.92$ & $23.56\pm10.81$ & $21.13$ \\
CATCH & $46.06\pm0.08$ & $15.47\pm0.10$ & $83.33\pm0.11$ & $45.10\pm0.08$ & $5.19\pm0.02$ & $45.57\pm0.04$ & $40.12$ \\
MtsCID & $69.28\pm0.33$ & $33.03\pm1.72$ & $92.21\pm0.18$ & $65.39\pm0.16$ & $10.32\pm0.14$ & $32.50\pm0.02$ & $50.45$ \\
COUTA & $13.03\pm0.34$ & $3.37\pm0.05$ & $66.46\pm7.13$ & $39.83\pm2.08$ & $4.87\pm0.06$ & $14.88\pm0.60$ & $23.74$ \\
DCDetector & $70.77\pm0.00$ & $30.42\pm0.00$ & $92.51\pm0.00$ & $66.34\pm0.00$ & $2.16\pm0.00$ & $34.19\pm0.00$ & $49.40$ \\
OMNI & $68.45\pm0.31$ & $32.58\pm0.07$ & $46.62\pm1.90$ & $23.30\pm0.03$ & $1.60\pm0.00$ & $31.28\pm0.00$ & $33.97$ \\
GDN3 & -- & -- & $8.55\pm1.34$ & $35.16\pm3.21$ & $5.45\pm8.02$ & $17.36\pm10.88$ & -- \\
PatchTST & $\mathbf{98.00\pm1.42}$ & $16.92\pm16.91$ & $58.12\pm13.40$ & $\mathbf{98.77\pm1.21}$ & $38.72\pm0.00$ & $29.90\pm0.00$ & $56.74$ \\
TimesNet & $\underline{97.88\pm1.70}$ & $37.39\pm28.49$ & $67.80\pm15.59$ & $\underline{98.64\pm1.17}$ & $43.30\pm0.00$ & $33.10\pm0.00$ & $63.02$ \\
TSLANet & $95.82\pm3.11$ & $15.69\pm15.38$ & $56.47\pm9.27$ & $97.70\pm1.67$ & $35.01\pm0.00$ & $64.91\pm0.00$ & $60.93$ \\
\midrule
MixMamba & $12.38\pm8.60$ & $4.87\pm4.88$ & $32.12\pm15.70$ & $17.62\pm11.83$ & $10.66\pm0.00$ & $14.24\pm0.00$ & $15.31$ \\
MambaAD & $48.20\pm1.86$ & $7.50\pm0.10$ & $76.22\pm1.29$ & $60.43\pm0.09$ & $66.07\pm2.84$ & $37.77\pm0.05$ & $49.37$ \\
MemMambaAD & $81.26\pm0.75$ & $\underline{42.78\pm0.23}$ & $\underline{99.59\pm0.05}$ & $82.72\pm0.92$ & $25.67\pm20.19$ & $\underline{74.59\pm2.02}$ & $\underline{67.77}$ \\
MOC & $48.64\pm3.75$ & $8.55\pm0.25$ & $56.64\pm1.87$ & $48.35\pm2.58$ & $15.20\pm14.12$ & $49.85\pm9.79$ & $37.87$ \\
\midrule
\textbf{\ourmethod{}} & $50.62\pm0.56$ & $\mathbf{98.38\pm0.52}$ & $\mathbf{99.98\pm0.00}$ & $59.07\pm0.24$ & $35.55\pm1.43$ & $\mathbf{88.12\pm0.19}$ & $\mathbf{71.95}$ \\
\bottomrule
\end{tabular}
}
\caption{Full VUS-PR results (\%). Entries report mean$\pm$standard deviation when available; Avg. is the macro-average of six dataset means. GDN3 lacks univariate results and thus has no average. Best/second-best means are bold/underlined.}
\label{tab:full_vus_pr}
\end{table*}

\section{Additional Ablations and Sensitivity Analysis}
\label{appendix_ablation_sensitivity}

\subsection{Ex-Conv Design Ablations}
Table~\ref{Ex_Conv_Ablation} evaluates branch depth, feature width $W$, internal channels $Ch$, and the number of stacked Ex-Conv blocks $N_1$. Three-layer branches improve the best scores on UCR, SWaT, and Exathlon, while AIOps varies by at most 2.0 percentage points across the tested widths. The strongest overall configuration uses $Ch=2$, and stacking more than one Ex-Conv block generally degrades performance, indicating that a compact local refinement is sufficient after SSD contextualization.


\subsection{Hyperparameter Sensitivity}
\begin{figure*}[!t]
    \centering
    \subfigure[UCR]{\includegraphics[width=0.32\linewidth]{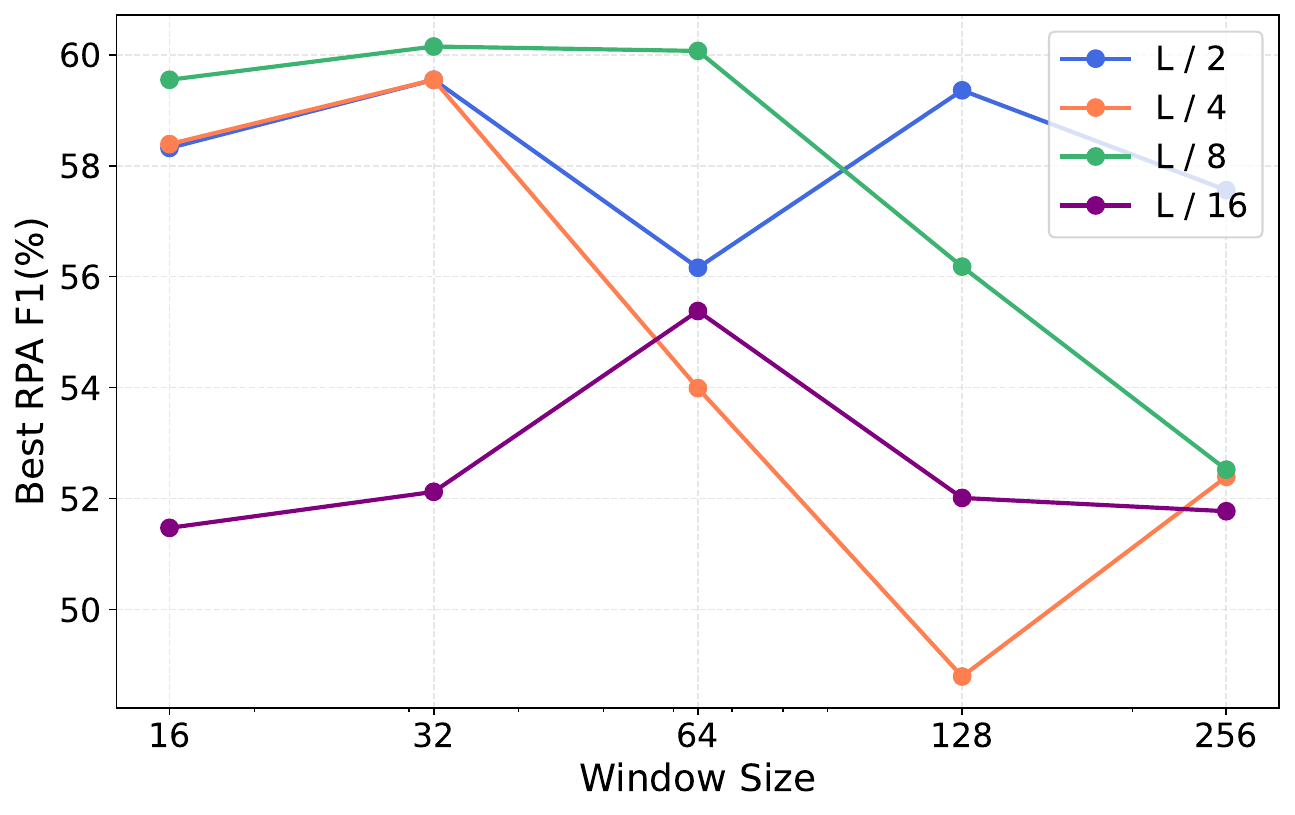}}
    \subfigure[AIOps]{\includegraphics[width=0.32\linewidth]{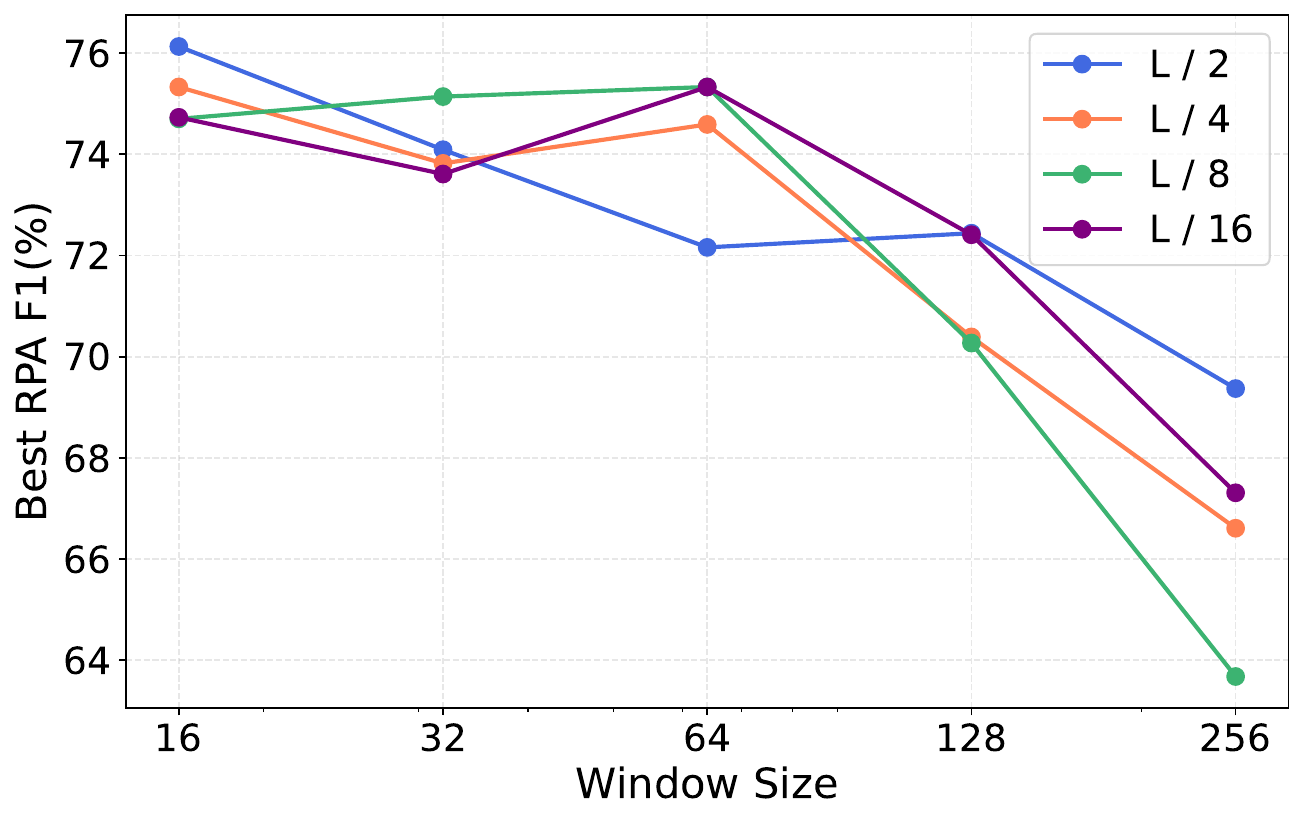}}
    \subfigure[SWaT]{\includegraphics[width=0.32\linewidth]{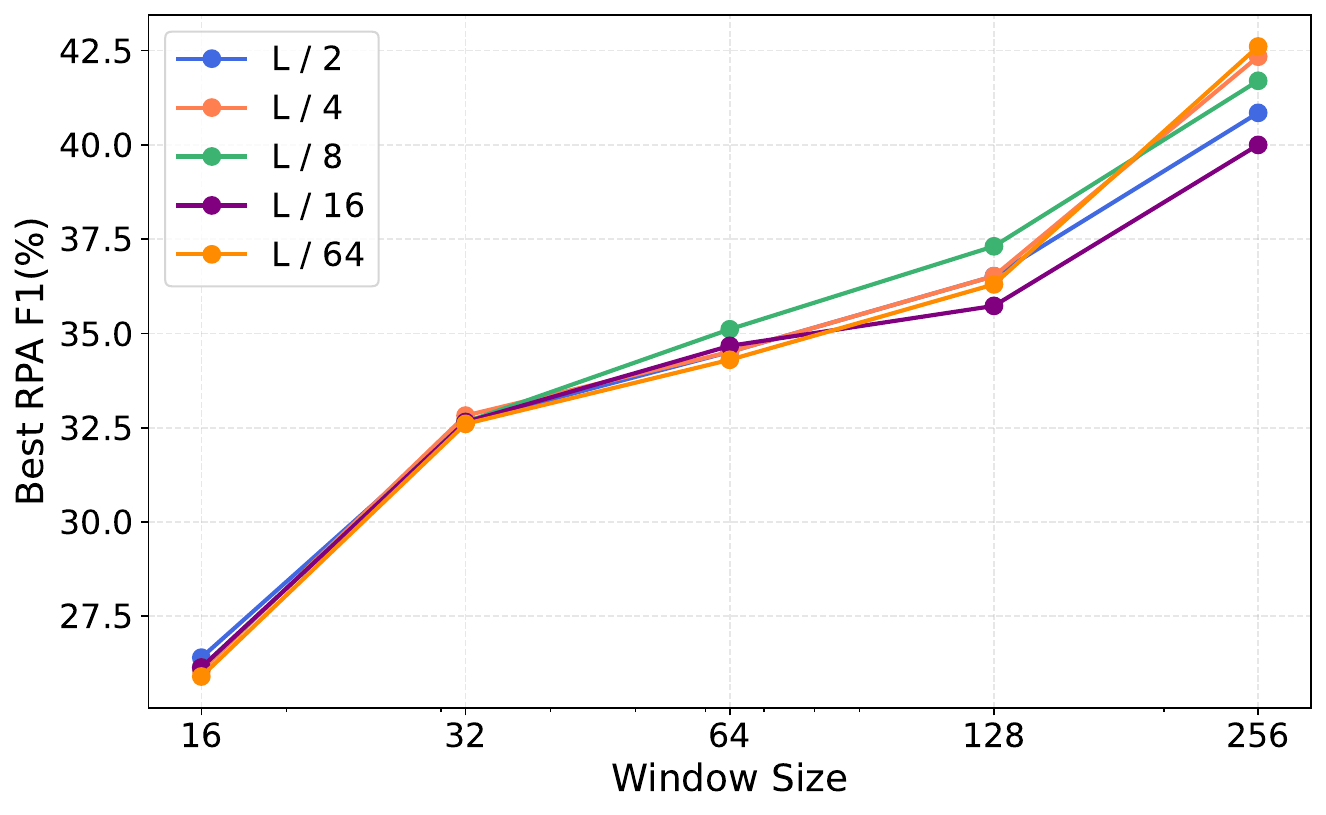}}
    \par
    \subfigure[SMD]{\includegraphics[width=0.32\linewidth]{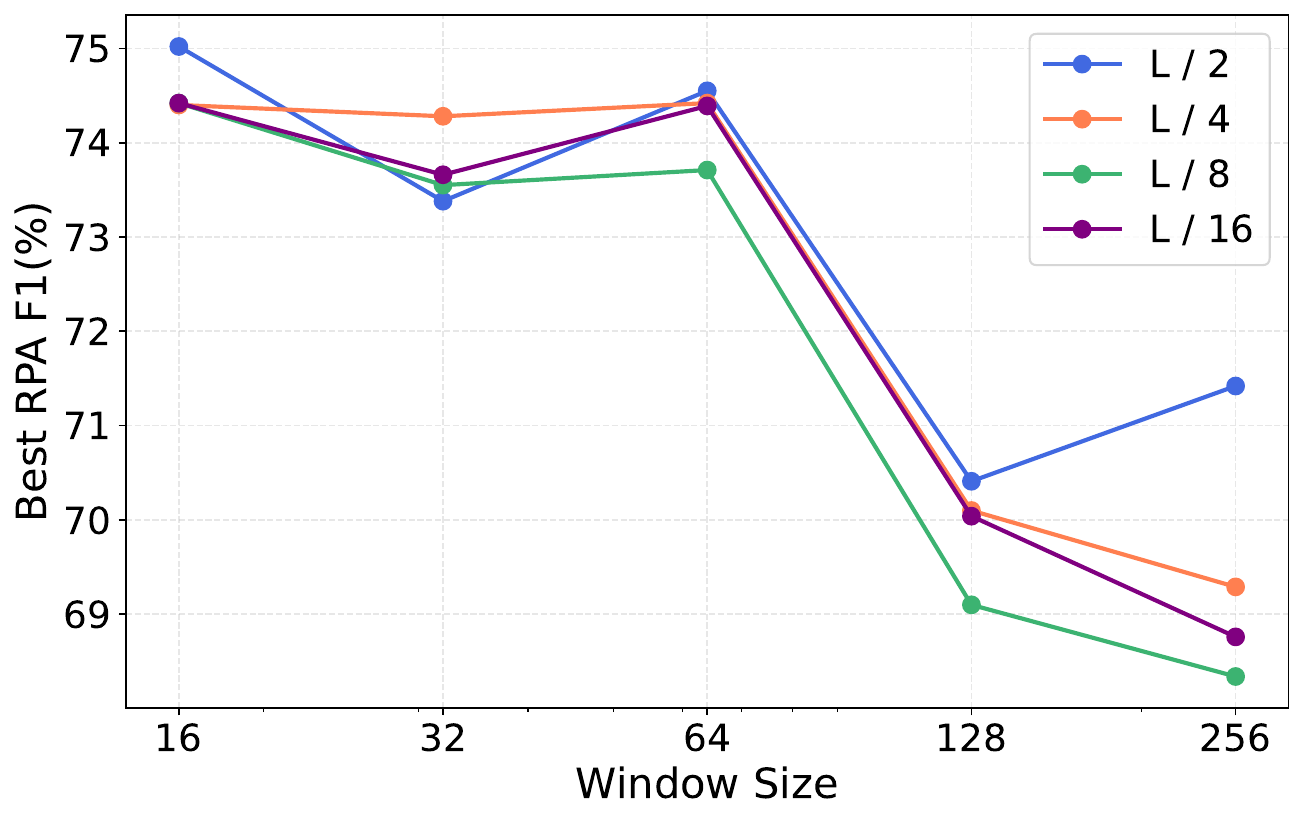}}
    \subfigure[Exathlon]{\includegraphics[width=0.32\linewidth]{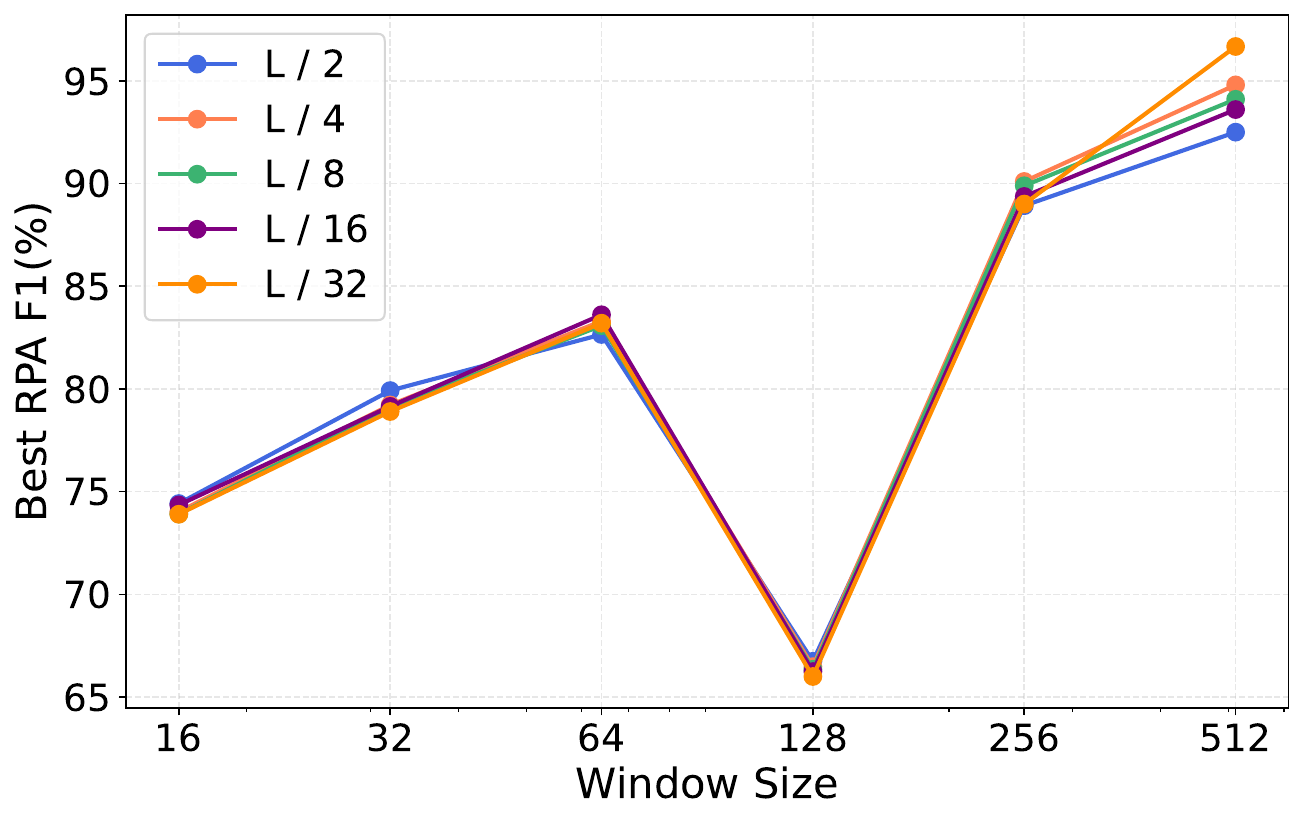}}
    \subfigure[ESA]{\includegraphics[width=0.32\linewidth]{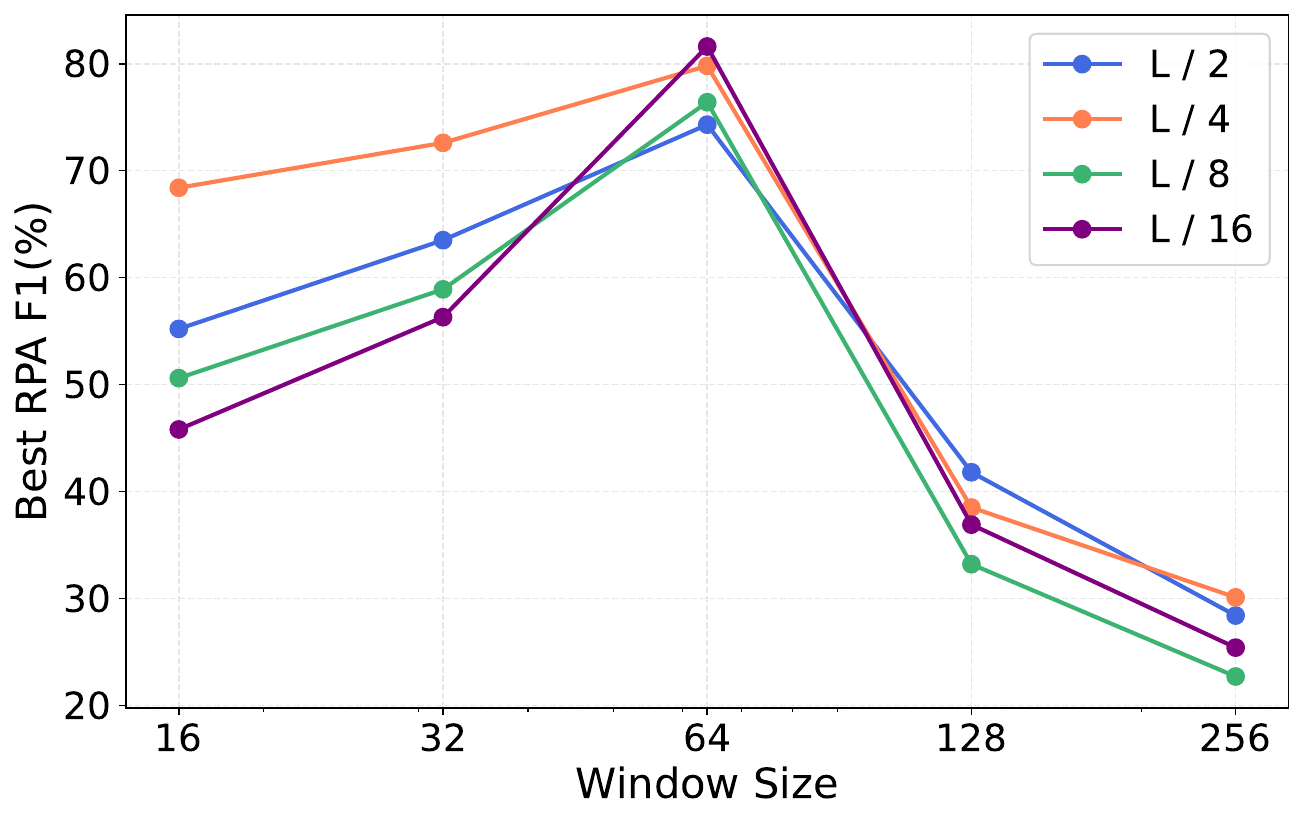}}
    \caption{Hyperparameter sensitivity on all six datasets. The x-axis denotes window length, the y-axis denotes Best RPA-F1, and colors denote bottleneck lengths.}
    \label{fig_hyperparameter_all}
\end{figure*}

We vary the window length $L$ from 16 to 256 (extended to 512 for Exathlon) and evaluate the bottleneck lengths shown in Figure~\ref{fig_hyperparameter_all}. 
The preferred temporal context is dataset-dependent: SWaT improves steadily as $L$ increases, ESA peaks at $L=64$ and then declines sharply, and SMD remains stable up to $L=64$ before degrading. 
Exathlon generally benefits from longer windows despite a pronounced dip at $L=128$, whereas excessively large windows impair UCR and AIOps. By comparison, the bottleneck-length curves exhibit similar trends on SWaT, SMD, Exathlon, and ESA, suggesting that performance on these datasets is more sensitive to temporal context than to the tested compression ratio. UCR shows a stronger interaction between the two hyperparameters.

\section{Computational Efficiency}
\label{appendix_efficiency}
\begin{figure*}[!t]
    \centering
    \subfigure[Inference time]{\includegraphics[height=0.20\textheight,keepaspectratio]{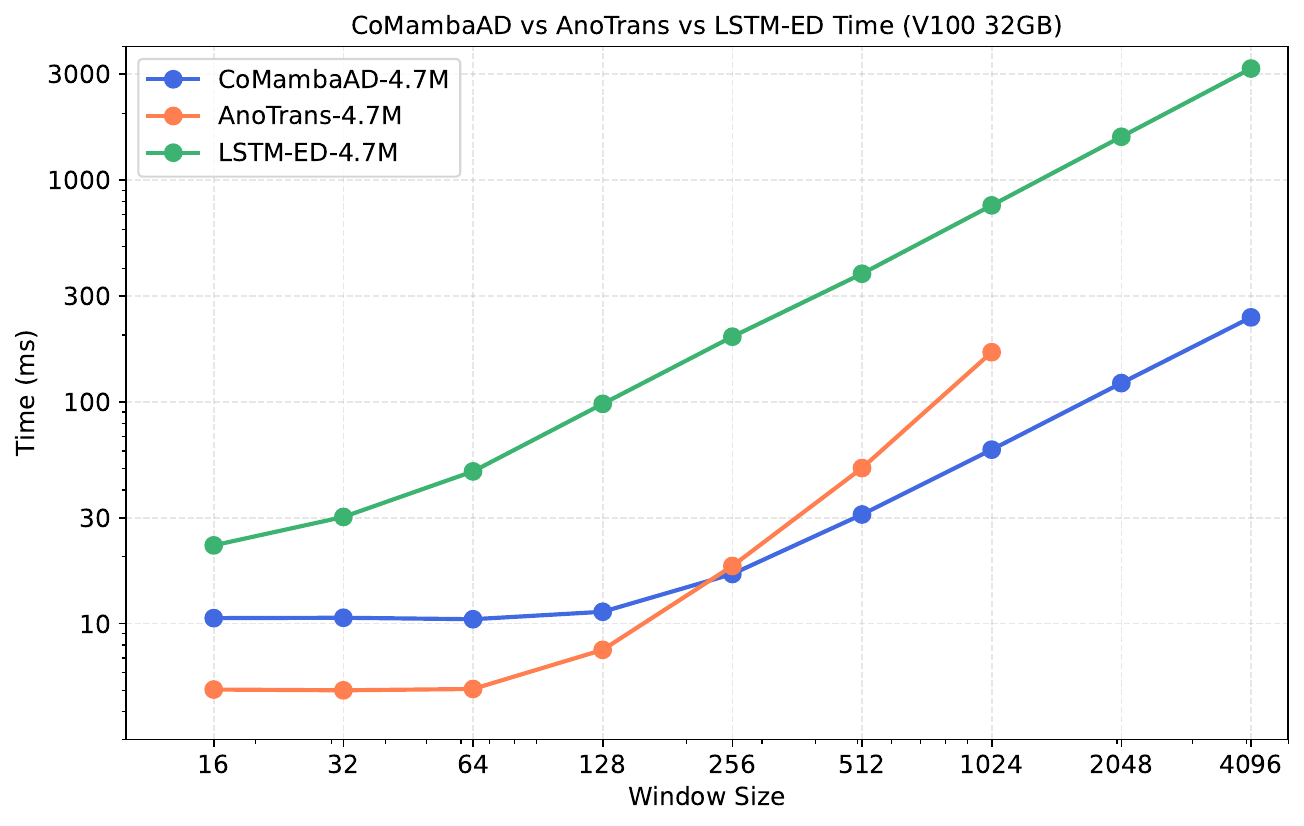}}
    \hfill
    \subfigure[GPU memory]{\includegraphics[height=0.20\textheight,keepaspectratio]{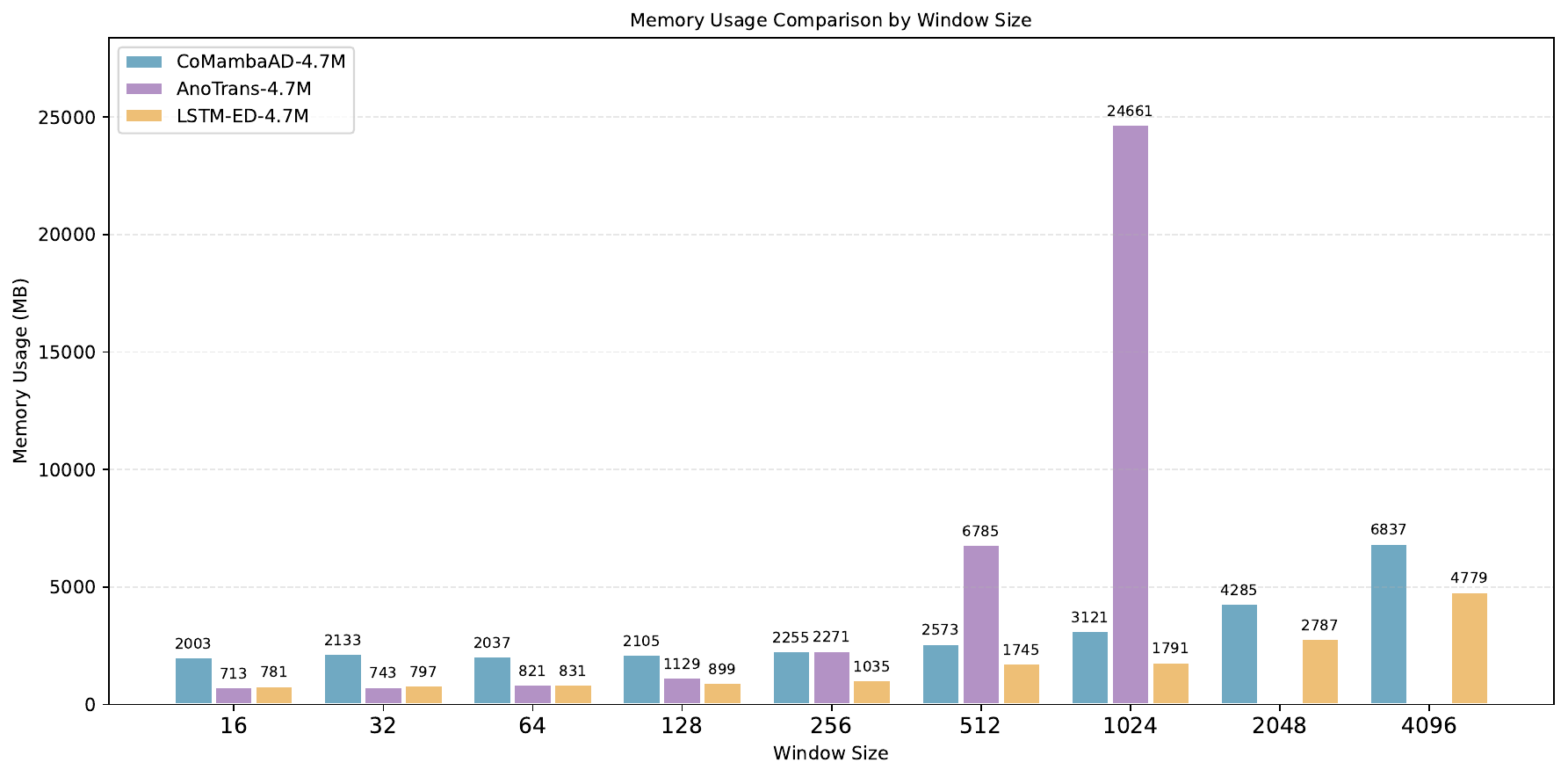}}
    \caption{Inference time and GPU memory versus window size for models matched at 4.7M parameters. The inference-time y-axis is logarithmic; missing AnoTrans points indicate out-of-memory runs.}
    \label{visual_computation}
\end{figure*}

All models are matched at 4.7M parameters and evaluated on one V100 32GB GPU. Figure~\ref{visual_computation} shows that \ourmethod{} is consistently faster than LSTM-ED and overtakes AnoTrans from window size 256 onward. Its memory grows from 2003 MB at $L=16$ to 6837 MB at $L=4096$. LSTM-ED uses less memory but incurs substantially higher latency, whereas AnoTrans reaches 24661 MB at $L=1024$ and runs out of memory at $L=2048$. Thus, the main advantage of \ourmethod{} is a favorable speed--memory trade-off at long windows, rather than uniformly minimal memory.

\section{Additional Visualizations}
\label{appendix_visual}

\subsection{UMAP Representations}
Figure~\ref{fig_umap_appendix} extends the AIOps and SMD visualizations in the main paper with the univariate UCR and multivariate SWaT datasets. In both cases, anomalous windows tend to lie near the boundaries of normal regions or form distinct groups in the learned representation space. Together with the main-paper results, the consistent patterns across four datasets suggest that \ourmethod{} learns representations that distinguish many anomalous patterns from normal ones in both univariate and multivariate settings. These visualizations serve as qualitative evidence, complementing the quantitative results reported in the main paper.

\subsection{Detection Curves}
\begin{figure*}[!t]
    \centering
    \begin{minipage}[t]{0.49\textwidth}
        \vspace{0pt}
        \centering
        {\small
        \setlength{\tabcolsep}{1mm}
        \begin{tabular}{@{}cccccccc@{}}
        \toprule
        Conv Type & $W$/$Ch$ & UCR & AIOps & SWaT & SMD & Exathlon & ESA \\
        \midrule
        \makecell{2$\times$Conv2d}
        & $W=8,16$ & 49.40 & 74.03 & 41.92 & 74.02 & 96.67 & 54.74 \\
        \cmidrule{1-8}
        \multirow{6}{*}{\makecell{6$\times$Conv2d \\ $Ch=2$}}
        & $W=4,8$ & 51.64 & 74.17 & 40.85 & 74.76 & 96.67 & 69.41 \\
        & $W=8,8$ & 54.52 & 74.17 & 40.96 & 74.34 & 96.67 & 51.28 \\
        & $W=8,16$ & \textbf{60.15} & \textbf{76.13} & 40.64 & 74.34 & 96.12 & \textbf{81.61} \\
        & $W=16,16$ & 54.24 & 72.00 & 41.50 & 74.48 & 96.67 & 76.85 \\
        & $W=16,32$ & 55.04 & 74.55 & 41.92 & 74.38 & 96.67 & 57.56 \\
        & $W=32,32$ & 56.19 & 73.07 & \textbf{42.61} & 74.74 & 96.49 & 67.53 \\
        \midrule
        \multirow{4}{*}{\makecell{6$\times$Conv2d \\ $W=8,16$}}
        & $Ch=1$ & 52.22 & 73.39 & 41.08 & 74.29 & \textbf{96.67} & 63.58 \\
        & $Ch=3$ & 54.02 & 73.94 & 41.17 & 74.92 & 96.67 & 62.68 \\
        & $Ch=4$ & 52.76 & 73.32 & 41.50 & 74.84 & 96.67 & 54.76 \\
        & $Ch=5$ & 52.96 & 73.70 & 41.27 & \textbf{75.02} & 96.67 & 72.91 \\
        \bottomrule
        \end{tabular}
        }
        \captionof{table}{Ex-Conv design ablations (Best RPA-F1, \%). Values are means over five random seeds.}
        \label{Ex_Conv_Ablation}
    \end{minipage}
    \hfill
    \begin{minipage}[t]{0.47\textwidth}
        \vspace{0pt}
        \centering
        \subfigure[UCR]{\includegraphics[width=0.44\linewidth,trim=0 0 0 22,clip]{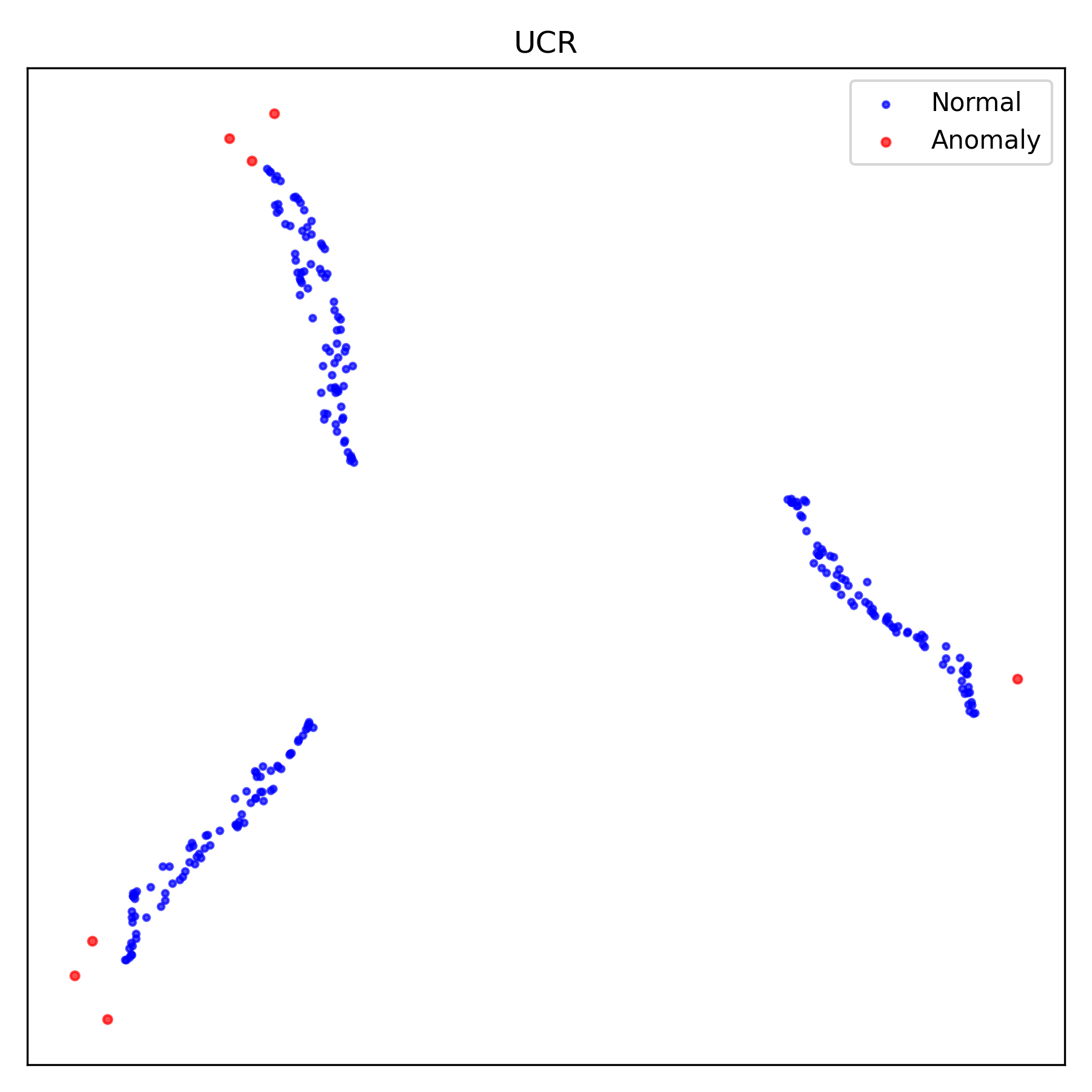}}
        \hfill
        \subfigure[SWaT]{\includegraphics[width=0.44\linewidth,trim=0 0 0 22,clip]{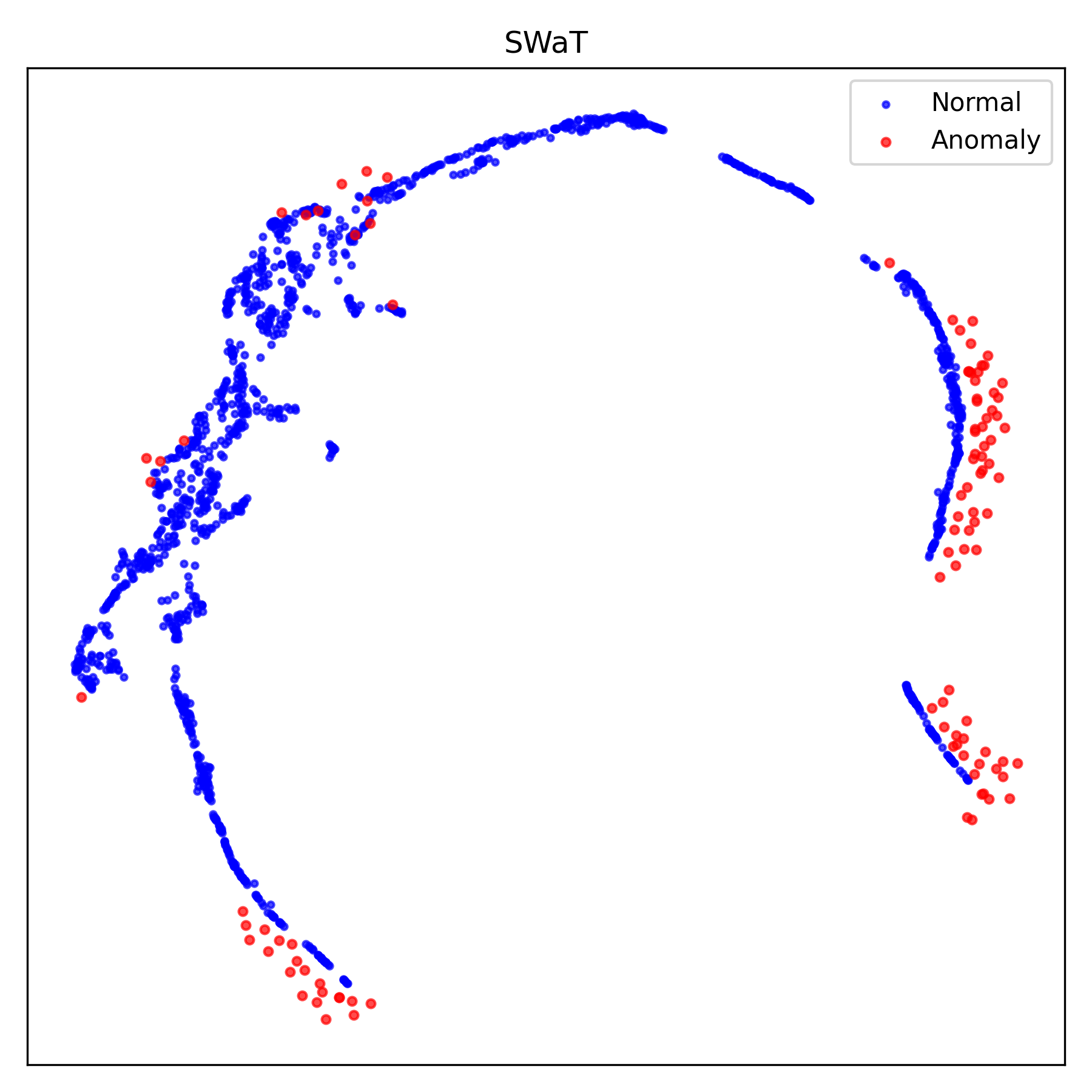}}
        \captionof{figure}{Additional UMAP projections. Blue and red denote normal and anomalous samples, respectively.}
        \label{fig_umap_appendix}
    \end{minipage}
    \par\medskip
    \subfigure[UCR]{\includegraphics[width=0.24\linewidth]{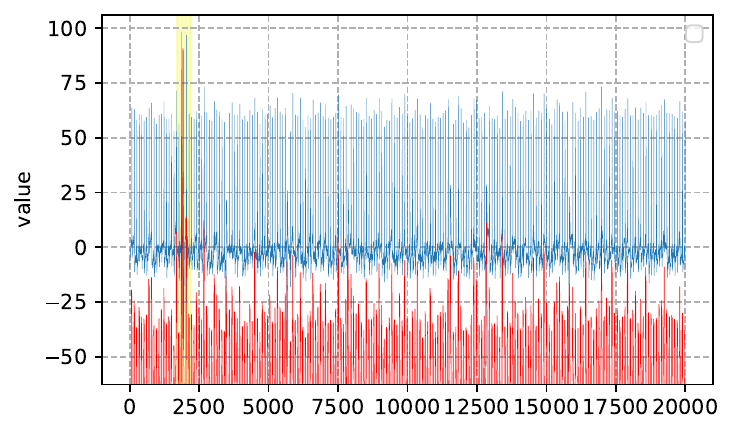}}
    \hfill
    \subfigure[SWaT]{\includegraphics[width=0.24\linewidth]{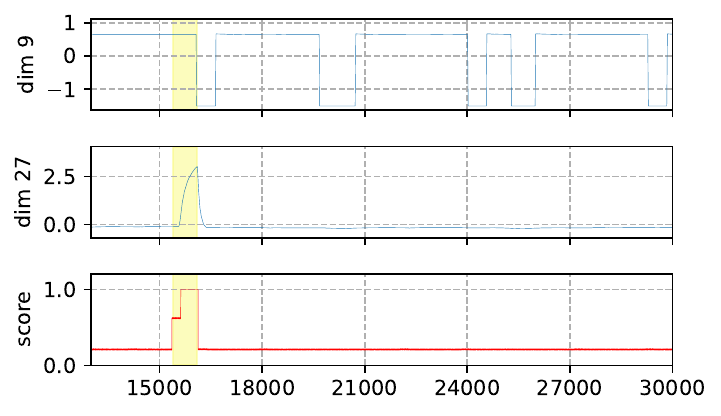}}
    \hfill
    \subfigure[Exathlon]{\includegraphics[width=0.24\linewidth]{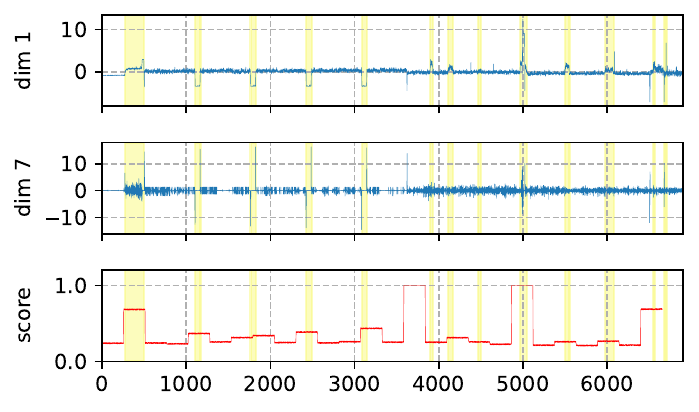}}
    \hfill
    \subfigure[ESA]{\includegraphics[width=0.24\linewidth]{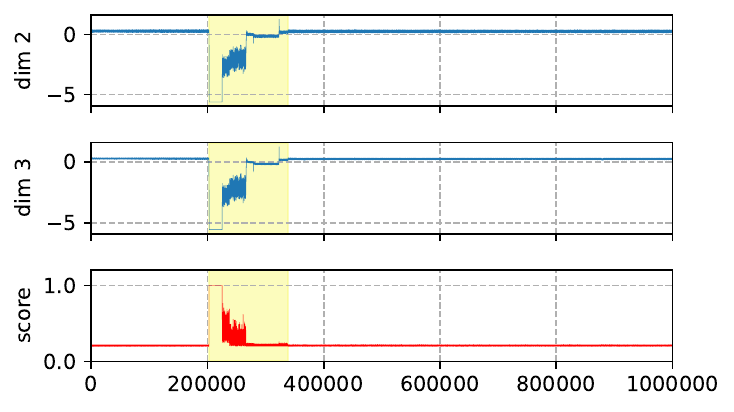}}
    \caption{Additional detection examples on UCR, SWaT, Exathlon, and ESA. Blue curves show observations, yellow regions indicate ground-truth anomalies, and red curves show anomaly scores.}
    \label{fig_detection_all}
\end{figure*}

Figure~\ref{fig_detection_all} provides additional detections on UCR, SWaT, Exathlon, and ESA, complementing the AIOps and SMD examples in the main paper. The predicted scores respond to both sparse point anomalies and sustained or coordinated multivariate deviations.

\FloatBarrier

\end{document}